\documentclass[11pt]{article}
\usepackage[preprint]{acl}
\usepackage{times}
\usepackage{latexsym}
\usepackage[T1]{fontenc}
\usepackage[utf8]{inputenc}
\usepackage{microtype}
\usepackage{inconsolata}
\usepackage{graphicx}
\usepackage{booktabs,multirow,makecell}
\usepackage{algorithm,algorithmic}
\usepackage{xcolor}
\usepackage{colortbl}
\usepackage{amsmath,amssymb,mathtools,amsthm}
\usepackage{tikz}
\usetikzlibrary{arrows.meta,positioning,calc}
\usepackage[capitalize,noabbrev]{cleveref}

\theoremstyle{plain}
\newtheorem{theorem}{Theorem}
\newcommand{\FL}{FastLoop}
\definecolor{good}{RGB}{0,128,60}
\definecolor{bad}{RGB}{200,40,40}
\definecolor{ours}{RGB}{232,240,252}
\newcommand{\ourrow}{\rowcolor{ours}}        
\newcommand{\ours}{\cellcolor{ours}}         
\newcommand{\ci}[1]{{\scriptsize$[#1]$}}     
\newcommand{\un}[2]{{\scriptsize #1$#2$}}     
\newcommand{\z}{\phantom{0}}              
\newcommand{\grp}[2]{\multicolumn{#1}{l}{\emph{#2}}\\} 
\newcommand{\yes}{\textcolor{good}{\checkmark}}
\newcommand{\no}{\textcolor{bad}{$\times$}}

\title{FastLoop: Accelerating Inference of Looped Language Models}
\author{David Berghaus\textsuperscript{1,2} \quad Rafet Sifa\textsuperscript{1,2,3} \quad Volkan Cevher\textsuperscript{4,5} \quad Arber Zela\textsuperscript{4} \\
\textsuperscript{1}Lamarr Institute for Machine Learning and Artificial Intelligence, Bonn, Germany \\
\textsuperscript{2}Fraunhofer IAIS, Sankt Augustin, Germany \quad
\textsuperscript{3}University of Bonn, Bonn, Germany \\
\textsuperscript{4}EPFL, Lausanne, Switzerland \quad
\textsuperscript{5}Amazon AGI}

\begin{document}
\maketitle

\begin{abstract}
Looped language models reuse a block of layers several times per token, which lets a small model match the accuracy of larger ones with a smaller GPU memory footprint. Standard inference, however, runs a token's loops one after another, keeps a separate key-value cache for every loop and processes the prompt at full depth. We present \FL{}, a training-free inference library for looped models, with a CUDA engine and ports to llama.cpp and MLX. \FL{} runs the loops of consecutive tokens in parallel, keeps per-loop caches only for recent tokens and prefills the prompt with a single loop. The parallel decoder is exact: in exact arithmetic, it provably emits the same tokens as sequential decoding, for greedy decoding and top-$p$ sampling alike. The two cache shortcuts are approximations, so we evaluate them on downstream tasks. On Dory1.0-4B, \FL{} decodes more than twice as fast as four-loop decoding at close to one-loop memory, with no significant accuracy loss on reasoning, instruction-following, long-context and agentic benchmarks. With \FL{}, Dory needs about as much memory as Qwen3.5-4B and matches Qwen3.5-9B on AIME 2025 and SWE-bench Verified. The parallel decoder also speeds up Ouro and Huginn.
\end{abstract}

\section{Introduction}

\begin{figure*}[t]
\centering
\includegraphics[width=\linewidth]{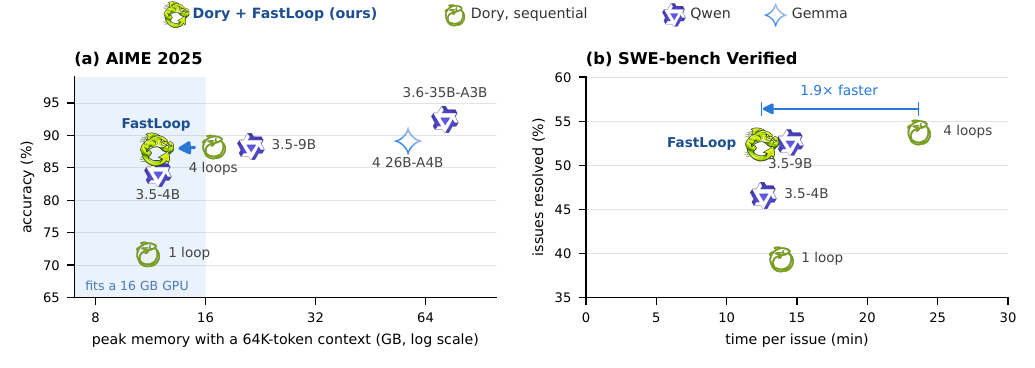}
\caption{\FL{} keeps Dory1.0-4B's four-loop accuracy while fitting a 16\,GB GPU (a) and resolving SWE-bench issues 1.9$\times$ faster (b); arrows go from four-loop decoding to \FL{}. All numbers are our own measurements (Dory in the \FL{} engine, the other models in vLLM). (a) AIME 2025 accuracy (\cref{tab:competitors}) against peak memory measured on one A100 with a 64K-token context (log scale; shaded: fits a 16\,GB GPU). (b) SWE-bench Verified on one A100, 500 issues with the same agent harness: issues resolved against mean wall-clock time per issue. Intervals in \cref{tab:tau3,tab:accuracy}.}
\label{fig:teaser}
\end{figure*}

When a language model runs on a single local GPU, its weights and key-value (KV) cache must fit in GPU memory, and memory bandwidth limits how fast it generates tokens for one user. Looped (recurrent-depth) language models~\citep{huginn,ouro,dory} need less memory for their weights: they apply the same block of layers several times per token, so the model grows deeper without growing larger. With four loops and 8\,GB of weights, NVIDIA's Dory1.0-4B matches or beats models two to six times its size on agentic benchmarks~\citep{dory}.

At inference time, however, looped models pay for their depth in three ways. Standard implementations run a token's loops one after another, so every generated token reads the recurrent weights $K$ times: with four loops in vLLM~\citep{vllm}, Dory decodes about three times more slowly than Qwen3.5-4B, a dense model of similar size. Every loop also keeps its own KV cache, which multiplies cache memory, and prefill runs all loops over every prompt token. The looped-model implementations in vLLM and llama.cpp, the most common runtimes for local inference, pay all three costs.

Prior training-free methods reduce one or two of these costs (\cref{tab:prior}). WaveFront~\citep{wavefront} and LoopSpec~\citep{loopspec} overlap the loops of consecutive tokens but keep a cache for every loop. RIPE~\citep{ripe} shrinks the cache but reports that this degrades the outputs of Ouro and Huginn. Phase-dependent depth~\citep{loopduet} prefills the prompt with fewer loops but leaves decoding sequential.

\begin{table}[t]
\centering
\footnotesize
\setlength{\tabcolsep}{1.5pt}
\begin{tabular}{l ccc cc}
\toprule
 & \multicolumn{3}{c}{Reduces cost of} & \multicolumn{2}{c}{Exact}\\
\cmidrule(lr){2-4}\cmidrule(lr){5-6}
Method & \makecell{Sequential\\loops} & \makecell{Per-loop\\KV} & \makecell{Deep\\prefill} & Greedy & Top-$p$\\
\midrule
Dory self-spec. & $\circ^d$ & -- & -- & \checkmark & \checkmark\\
WaveFront & \checkmark & $\circ^a$ & -- & \checkmark & --\\
LoopSpec & \checkmark & -- & -- & \checkmark & \checkmark\\
CopyLoop & \checkmark & -- & -- & \checkmark & --\\
DAS & \checkmark & -- & -- & \checkmark & --\\
RIPE & $\circ^b$ & \checkmark & -- & \checkmark & --\\
Diffusion forcing & \checkmark & $\circ^c$ & -- & -- & --\\
Phase-dep.\ depth & -- & -- & \checkmark & -- & --\\
\midrule
\ourrow \FL{} & \checkmark & \checkmark & \checkmark & \checkmark & \checkmark\\
\bottomrule
\end{tabular}\par\vspace{3pt}
{\raggedright\footnotesize $^a$ Only in its approximate shared-cache mode; the exact columns refer to its per-loop mode. $^b$ Sequential drafts verified in one batched pass. $^c$ Approximate latest-state cache. $^d$ 1.7--2.1 loop passes per token on Dory, measured in the setting of \cref{tab:speed}.\par}
\caption{Which of the three costs of looped-model inference each training-free method reduces, and relative to which reference it is exact. \checkmark: yes; $\circ$: partly (footnotes); --: no or not claimed. Exact: equal to a sequential reference in exact arithmetic (for sampling: in distribution). Methods: Dory self-speculation~\citep{doryreport}, WaveFront~\citep{wavefront}, LoopSpec~\citep{loopspec}, CopyLoop~\citep{copyloop}, depth-asynchronous self-speculation (DAS)~\citep{das}, RIPE~\citep{ripe}, phase-dependent depth~\citep{loopduet}, diffusion-forcing sampler~\citep{geiping2025parallel}. For RIPE and \FL{} the sequential reference uses their windowed cache (and, for \FL{}, the one-loop prefill); for the others it is the original per-loop model.}
\label{tab:prior}
\end{table}

\FL{} reduces all three costs without retraining. It runs the loops of consecutive tokens in parallel, keeps per-loop keys and values only for recent tokens and prefills the prompt with one loop. The parallel decoder is exact: in exact arithmetic, it emits the same tokens as sequential decoding with the same cache, which we prove in Lean~4. The two cache shortcuts are approximations. They work for Dory, whose predictions change little after the first loop, but not for Ouro~\citep{ouro}; a teacher-forced check that takes seconds tells the two cases apart (\cref{sec:cross}).

On Dory1.0-4B, \FL{} decodes 2.1--2.3$\times$ faster than four-loop decoding while needing about as much memory as one-loop decoding. Pooled over GPQA, IFBench, AIME and LongBench-v2, its accuracy is 0.9 points below that of four-loop decoding (95\% interval $[-3.2, 1.4]$), and no single benchmark, the agentic ones included, shows a significant difference. As an agent, Dory with \FL{} takes about half as long per SWE-bench Verified issue as with four-loop decoding (1.9$\times$ faster; 1.75$\times$ on $\tau^3$-bench banking). In our measurements, it needs the memory of Qwen3.5-4B and matches Qwen3.5-9B on AIME 2025 and SWE-bench Verified (\cref{fig:teaser}).

\paragraph{Contributions.}
\begin{itemize}
\item \textbf{A library for running looped models locally:} a CUDA engine for Dory, Ouro and Huginn, with ports to llama.cpp~\citep{llamacpp} and MLX~\citep{mlx}, released as open source.\footnote{\url{https://github.com/David-Berghaus/fastloop}}
\item \textbf{An exact parallel decoder with a smaller cache and cheaper prefill:} a windowed per-loop cache with per-token depths, a one-loop prompt prefill and a schedule that checks drafts after every loop (\cref{sec:method}). We prove in Lean~4~\citep{lean4} that the decoder is exact for greedy decoding and top-$p$ sampling (\cref{sec:theory}, \cref{app:proof}), and give a teacher-forced check that indicates when the cache shortcuts are safe (\cref{sec:cross}).
\item \textbf{An evaluation on six benchmarks, two of them agentic:} on Dory1.0-4B, \FL{} decodes more than twice as fast as four-loop decoding with about the memory of one-loop decoding, and its accuracy does not differ significantly from four-loop decoding on any benchmark. We also compare Dory with dense models under the same memory budget (\cref{sec:experiments}).
\end{itemize}

\section{Preliminaries}
\label{sec:prelim}

\paragraph{Looped language models.} We write a looped model as an input block $E$, a recurrent block $F$ and an output block $D$. For token $t$ with input representation $x_t$, the recurrent state is updated $K$ times,
\begin{equation}
\begin{aligned} s_t^{(0)} &= x_t,\\ s_t^{(j)} &= F\big(s_t^{(j-1)}, x_t;\, \mathcal{C}^{(j)}_{<t}\big),\ \ j=1,\dots,K,\end{aligned}
\end{equation}
and the next token is sampled from the output distribution of $D(s_t^{(K)})$. One application of $F$ is a \emph{loop}, and the number of loops a token receives is its \emph{depth}. The attention sublayers of $F$ read the cached keys and values $\mathcal{C}^{(j)}_{<t}$ of earlier tokens; we write $(k_u^{(j)}, v_u^{(j)})$ for the keys and values that these sublayers produce for token $u$ in its $j$-th loop. \emph{Prefill} processes the prompt in parallel before decoding: it fills the cache and produces the logits of the first generated token. The models we study loop in different ways. Dory~\citep{dory} normalizes states to the unit sphere and injects $x_t$ in every loop, Ouro~\citep{ouro} iterates its whole layer stack without input injection, and Huginn~\citep{huginn} starts from a random state instead of $x_t$ and runs 32 loops by default. Implementations also differ in what $\mathcal{C}^{(j)}$ contains. With \emph{per-loop} caching, Dory's reference mode, loop $j$ of a token attends to the loop-$j$ keys and values of earlier tokens. With \emph{last-loop} caching, it attends to their final-loop keys and values.

\paragraph{Memory traffic and cache size.} At batch size one, decoding is memory-bound: its speed is set by how fast the weights can be read from memory. Dory stores 4.0B parameters (8\,GB in bf16). Because the recurrent block is read once per loop, one- and four-loop decoding read about 3.6B and 9.1B parameters per token. Only Dory's nine global attention layers grow the cache with the context; the others use a 1024-token sliding window. The cache therefore grows by 36\,KiB per token with one loop or a last-loop cache, and by 96\,KiB with a four-loop per-loop cache (\cref{app:impl}). Prefill runs every loop over every prompt token, so its compute also grows with the number of loops.

Compared with a one-loop model of the same size, a four-loop model thus pays three extra costs: it runs its loops sequentially, stores per-loop KV entries and prefills at full depth. \Cref{sec:kv} reduces the last two costs, and \cref{sec:parallel} the first.

\section{Method}
\label{sec:method}

\subsection{Overview}

\FL{} replaces the cache and the decoding loop of a looped model and leaves its weights unchanged. The cache (\cref{sec:kv}) keeps loop-specific keys and values only for a short window of recent tokens and final-loop entries for all other tokens; most of the prompt is prefilled with a single loop. Parallel loop decoding (\cref{sec:parallel}) then advances several tokens by one loop each in the same forward pass. \Cref{alg:wave} summarizes one decoding step, and \cref{fig:wave} shows the schedule.

\subsection{A KV cache for looped models}
\label{sec:kv}

Each token $u$ has a depth $d_u$. All prompt tokens except the last 512 form the \emph{prompt body}, which is prefilled with $d_u = k_{\text{ctx}}$ loops, one by default. The last 512 prompt tokens (the \emph{deep tail}, which in a chat usually holds the latest question) and all generated tokens have $d_u=K$. The cache keeps loop-specific entries only for deep tokens within $R$ positions of the query (the \emph{per-loop window}). For a query at generated position $t$ in loop $j$, the keys and values of an earlier token $u$ are
\begin{equation}
\label{eq:cache}
\mathcal{C}^{(j)}_t(u) = \begin{cases} \big(k_u^{(j)}, v_u^{(j)}\big) & d_u{=}K,\ t{-}u{<}R,\\[2pt] \big(k_u^{(d_u)}, v_u^{(d_u)}\big) & \text{else.}\end{cases}
\end{equation}
A query thus sees recent deep tokens at its own loop, and older tokens and the prompt body at their final loop. The rule contains two familiar caches as special cases: with $R=\infty$, $k_{\text{ctx}}=K$ and exact per-loop prefill, it is standard per-loop decoding, and with $R=0$, last-loop decoding. If all tokens have the same depth, it is the windowed cache of RIPE~\citep{ripe}, whose authors proved that verifying several drafted tokens in one pass reproduces sequential decoding with this cache, and found that the cache damages outputs on Ouro and Huginn. We add per-token depths, so that a prompt body prefilled with one loop and a deep tail can share one cache.

For each loop, the per-loop entries are stored in a fixed-size ring buffer, in which a new token overwrites the oldest one. The buffer has $R+W$ slots: $R$ for the window and $W$ for the tokens that are decoded at the same time (\cref{sec:parallel}). The extra storage therefore does not grow with the context; on Dory, with the default window of $R=4096$ tokens, it is 0.6\,GB (\cref{app:impl}).

Both shortcuts are approximations. On Dory, neither changes task scores significantly (\cref{sec:depth}), plausibly because a token's keys and values change only slightly after its first loop. \citet{loopduet} proposed giving the prompt fewer loops than the answer and tested it on prompts of a few thousand tokens; we keep a 512-token deep tail and evaluate contexts of up to 122K tokens. \Cref{app:impl} gives prefill details.

\subsection{Parallel loop decoding}
\label{sec:parallel}

\begin{figure}[t]
\centering
\begin{tikzpicture}[x=1.3cm,y=0.6cm,font=\footnotesize]
\foreach \j in {1,...,4} \node[left] at (0.5,\j) {loop \j};
\foreach \t/\lab in {1/$t$,2/$t{+}1$,3/$t{+}2$,4/$t{+}3$} \node at (\t,0.25) {\lab};
\node at (2.5,-0.35) {token};
\foreach \t in {1,...,4} \foreach \j in {1,...,4} {
  \pgfmathtruncatemacro{\p}{\t+\j-1}
  \ifnum\p=4
    \node[draw=orange!80!black, thick, rounded corners=1pt, minimum width=0.95cm, minimum height=0.5cm, fill=orange!25] at (\t,\j) {pass \p};
  \else
    \node[draw=black!40, rounded corners=1pt, minimum width=0.95cm, minimum height=0.5cm, fill=blue!6] at (\t,\j) {pass \p};
  \fi}
\end{tikzpicture}
\caption{Parallel loop decoding with $K{=}4$ when all drafts are correct. Cell $(t,j)$, loop $j$ of token $t$, is computed in the pass shown; a \emph{pass} is one evaluation of the model over all in-flight tokens, each advancing by one loop. The highlighted cells, one loop each of four different tokens, form pass 4. Token $t{+}1$ enters as a draft sampled from token $t$ after one loop; when token $t$ finishes its fourth loop, its final sample confirms or replaces the draft.}
\label{fig:wave}
\end{figure}
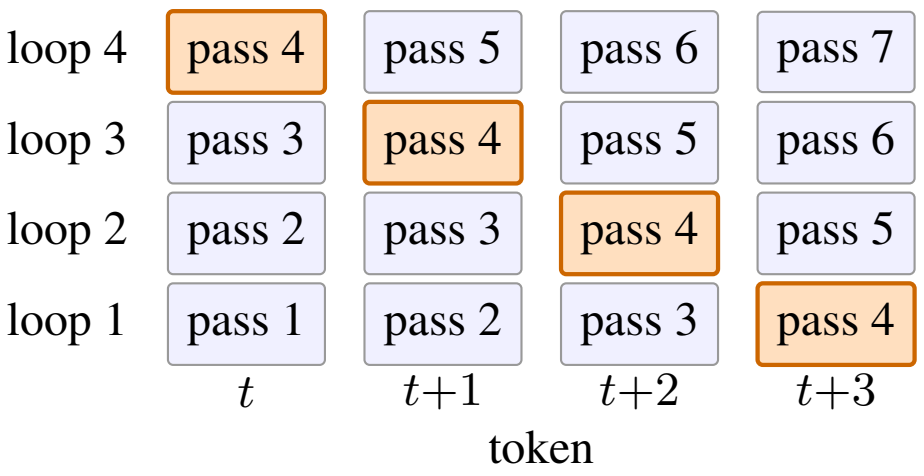

Standard decoding finishes all $K$ loops of token $t$ before token $t+1$ is known. Because all loops share the same weights, however, one forward pass can advance tokens that are at different loops. Following WaveFront decoding~\citep{wavefront} and LoopSpec~\citep{loopspec}, parallel loop decoding keeps up to $W$ \emph{in-flight} tokens, which have started but not finished their $K$ loops; older tokens are always at later loops than newer ones. One pass runs the input block $E$, one loop of the recurrent block $F$ and the output block $D$ over all in-flight tokens, so every in-flight token advances by one loop (\cref{fig:wave}), and each token's attention reads the cache entries of its own loop. The newest token proposes the next token from its current, shallow state, and the oldest token, once it has completed $K$ loops, produces the final sample for the next position. At batch size one, a pass is dominated by reading the weights, so advancing up to $W$ tokens takes only slightly longer than advancing one.

A proposed token, or \emph{draft}, can be wrong. After each pass, every in-flight token predicts its successor from its updated state. Going from the oldest token to the newest, the first successor that differs from its predecessor's prediction is replaced by that prediction and restarted at loop zero, and all later in-flight tokens are discarded (\cref{app:alg} gives \cref{alg:wave} and a worked example). Only the prediction of the oldest token after its $K$-th loop is final; younger predictions are proposals. This is the Jacobi fixed-point iteration of parallel decoding~\citep{jacobi,lookahead}, applied along the depth of a looped model: the final loop of each token verifies its successor, so no draft model or separate verification pass is needed. WaveFront and LoopSpec check drafts only at fixed depths. We check after every loop, so a draft that becomes wrong at loop two is replaced before more work is spent on it. In bf16 reasoning runs in the same engine, this raises decode throughput by 8--11\% over checking only at full depth; in fp32, both schedules reproduce sequential decoding exactly (\cref{app:controls}).

For exactness, a token at loop $j$ must read the loop-$j$ keys and values of its in-flight predecessors. Because predecessors are always ahead in depth, these entries were computed in earlier passes, but a shared last-loop cache would already have overwritten them with later loops; this is why WaveFront's shared-cache mode is approximate~\citep{wavefront}. The ring buffers of \cref{sec:kv} keep these entries: in-flight predecessors are at most $W{-}1$ positions back, so $R\ge W$ places them inside the per-loop window.

\subsection{Lossless sampling}
\label{sec:sampling}

With sampling, a draft is drawn from the output of an intermediate loop and the final token from the output of the last loop. Independent draws from these two distributions can disagree even when the distributions are close. We therefore fix one Gumbel score for every position and vocabulary entry and reuse it at every depth (the Gumbel-max trick). Each prediction is then an ordinary sample, and a shallow and the final prediction agree unless the logits change enough to reorder the perturbed scores. For position $t$ and vocabulary entry $v$, a uniform number $U_{t,v}$ is obtained by hashing the triple (seed, $t$, $v$), and $g_{t,v} = -\log(-\log U_{t,v})$. With temperature $T>0$, a token for position $t$ is sampled from logits $z$ as
\begin{equation}
\textsc{Sample}(z, t) = \arg\max_{v \in \mathcal{V}(z)}\ \big(z_v/T + g_{t,v}\big),
\end{equation}
where the nucleus $\mathcal{V}(z)$ is the smallest set of most probable tokens of $\mathrm{softmax}(z/T)$ whose mass reaches the top-$p$ threshold $\alpha$, chosen from the unperturbed logits with deterministic tie-breaking. Each depth computes its own nucleus with the same scores, and the sequential reference uses the same sampler. \citet{daliri} introduced this coupling for speculative decoding with a separate draft model and showed that, for a fixed seed, it makes the output independent of the drafter. We apply it to drafts from intermediate loops of the same model, add a top-$p$ nucleus, replace drafts at every loop and prove exactness for this schedule (\cref{thm:exact}). Compared with the rejection sampling of LoopSpec~\citep{loopspec}, which matches sequential decoding only in distribution, the coupling costs Dory about one percentage point of draft agreement (\cref{app:alg}). Greedy decoding needs no coupling.

\subsection{Exactness}
\label{sec:theory}

\begin{theorem}[informal]
\label{thm:informal}
If the parallel and sequential decoders start from the same prefill and use the same cache rule and the same random scores, they emit the same tokens in exact arithmetic. With an ideal table of random scores, these tokens are distributed as in ordinary temperature/top-$p$ sampling. This requires deterministic, causal layers; a model that starts each token from a random state, such as Huginn, must draw that state once per position and reuse it.
\end{theorem}
\Cref{thm:exact} in \cref{app:proof} states this formally; the proof, an induction over decoding steps, is machine-checked in Lean~4~\citep{lean4,mathlib}. The reference here is sequential decoding with the same windowed cache and one-loop prefill, not the original per-loop model, and \cref{sec:experiments} measures what these approximations cost. In floating point, a pass over several tokens and a single-token step use different matrix shapes and can therefore round differently. In fp32 we observe identical outputs for Dory, Ouro and Huginn (\cref{sec:exact}). In bf16, parallel and sequential decoding produce different continuations but no significant accuracy difference (\cref{app:controls}), so we evaluate the accelerated configurations on tasks. With batch-invariant kernels, the guarantee would hold bit for bit in low precision.

\section{Experiments}
\label{sec:experiments}

\subsection{Setup}

\paragraph{Implementations.}\label{sec:library} The CUDA engine has a model-agnostic core with adapters for Dory, Ouro and Huginn. It captures each decoding pass as a CUDA graph and uses a Triton attention kernel for mixed-depth batches (\cref{app:impl}). The llama.cpp fork runs on CUDA and CPU with quantized GGUF weights, and the MLX port targets Apple Silicon. All three implementations share the same scheduler, sampler and cache design. Each reproduces sequential decoding token for token in fp32, and on Dory the three agree with each other in all fp32 settings we tested (\cref{app:exact}).

\paragraph{Models and tasks.} The main model is Dory1.0-4B ($K{=}4$), run in reasoning mode with NVIDIA's recommended settings (temperature 1.0, top-$p$ 0.95) and a 32K-token output budget. We evaluate GPQA-Diamond~\citep{gpqa} (198 questions), IFBench~\citep{ifbench} (300 prompts, prompt-level loose accuracy), AIME 2025 (30 problems, 4--10 seeds) and LongBench-v2~\citep{longbenchv2} (the 286 items that fit in 122K tokens). The agentic tasks are SWE-bench Verified~\citep{swebench} and the banking domain of $\tau^3$-bench~\citep{tau2bench}. We use Ouro-1.4B ($K{=}4$) and Huginn-0125 ($K{=}32$) for speed, exactness and cache tests, and also evaluate Huginn on GSM8K~\citep{gsm8k}.

\paragraph{Hardware and statistics.} We measure speed and memory on one A100-80GB in bf16 at batch size one, generating 512 tokens after a real-text prompt. The Dory baselines run in the same engine as \FL{}, so that only the decoding method differs (\cref{tab:speed} also lists Dory in vLLM). Other models run in vLLM~0.33; for their throughput we report the better of plain and speculative decoding, while agent runs use plain decoding. We report paired bootstrap intervals and two-sided sign tests; a non-significant test is not evidence of equivalence (\cref{app:setup}).

\begin{table*}[t]
\centering
\small
\begin{tabular}{l rrr rrr rrr}
\toprule
 & \multicolumn{3}{c}{Decode tok/s $\uparrow$} & \multicolumn{3}{c}{TTFT (s) $\downarrow$} & \multicolumn{3}{c}{Peak memory (GB) $\downarrow$}\\
\cmidrule(lr){2-4}\cmidrule(lr){5-7}\cmidrule(lr){8-10}
Variant & 1K & 32K & 128K & 1K & 32K & 128K & 1K & 32K & 128K\\
\midrule
\grp{10}{One loop (reference)}
$K{=}1$, vLLM & 115 & 106 & 87 & 0.05 & 1.7 & 13.2 & 8.6 & 12.1 & 15.8\\
$K{=}1$, sequential & 132 & 120 & 91 & 0.06 & 2.5 & 15.9 & 8.5 & 9.9 & 13.5\\
\midrule
\grp{10}{Four loops}
$K{=}4$, vLLM & 45 & 41 & 34 & \textbf{0.11} & 4.5 & 35.2 & 9.0 & 17.5 & 27.3\\
$K{=}4$, sequential & 51 & 45 & 33 & 0.17 & 6.7 & 42.3 & \textbf{8.9} & 12.9 & 24.6\\
$K{=}4$, self-speculative$^\ast$ & 84 & 65 & 52 & 0.15 & 7.7 & 49.5 & 9.1 & 13.6 & 26.9\\
\ourrow \FL{} & \textbf{112} & \textbf{95} & \textbf{75} & 0.12 & \textbf{2.6} & \textbf{16.1} & 9.1 & \textbf{10.5} & \textbf{14.1}\\
\ourrow \quad vs.\ $K{=}4$, sequential & 2.2$\times$ & 2.1$\times$ & 2.3$\times$ & 1.4$\times$ & 2.6$\times$ & 2.6$\times$ & $+0.2$ & $-2.4$ & $-10.5$\\
\bottomrule
\end{tabular}
\caption{Decode speed, time to first token (TTFT) and peak allocated memory for Dory1.0-4B on one A100-80GB (bf16, batch 1, $T{=}1$, 512 generated tokens) at prompt lengths of 1K, 32K and 128K tokens. Sequential and self-speculative$^\ast$ rows use the same engine and kernels as \FL{}; vLLM $K{=}4$ uses per-loop KV. $^\ast$Dory report~\citep{doryreport}: eight one-loop drafts, verified with four loops. Last row: speedup and memory difference of \FL{} (shaded) relative to sequential four-loop decoding. Bold: best four-loop result per column.}
\label{tab:speed}
\end{table*}

\begin{table*}[t]
\centering
\small
\setlength{\tabcolsep}{5pt}
\begin{tabular}{l cccc cc}
\toprule
 & \multicolumn{4}{c}{Non-agentic} & \multicolumn{2}{c}{Agentic$^\ddagger$}\\
\cmidrule(lr){2-5}\cmidrule(lr){6-7}
Variant & GPQA-Diamond & IFBench & AIME 2025 & \makecell{LongBench-v2\\($\le$122K)} & \makecell{SWE-bench\\Verified} & \makecell{$\tau^3$-bench\\banking}\\
\midrule
One loop & 66.2 & 73.0 & 71.7 & 45.1 & 39.4 & \z6.7\\
Four loops, full per-loop KV & \textbf{74.7} & 77.7 & \textbf{88.3} & \textbf{50.7}\rlap{$^\ast$} & \textbf{53.8} & \textbf{11.9}\\
\ourrow \FL{} & 72.2 & \textbf{78.0} & 87.8 & 49.7 & 52.4 & 10.8\\
\midrule
\FL{} $-$ four loops & $-2.5$ & $+0.3$ & $-1.1$ & $-1.0$ & $-1.4$ & $-1.0$\\
\quad 95\% CI & \ci{-6.6, 1.0} & \ci{-3.3, 4.0} & \ci{-3.9, 1.7} & \ci{-5.6, 3.5} & \ci{-4.8, 2.0} & \ci{-5.7, 3.6}\\
Items & 198 & 300 & \z30\rlap{$^\dagger$} & 286 & 500 & 194\\
\bottomrule
\end{tabular}
\\[3pt]\begin{minipage}{0.82\textwidth}\footnotesize $^\ast$ Four-loop prefill and full per-loop cache, 28.8\,GB peak memory against 15.0\,GB for \FL{}. $^\dagger$ 30 problems; one loop over 4 seeds, four loops over 10, \FL{} over 6. The difference and its interval compare \FL{} with four loops on the same 6 seeds (four loops: 88.9 on these seeds), resampling problems. $^\ddagger$ Agentic, Dory as the agent with a 32K-token budget per reply (\cref{app:agentic}); $\tau^3$: 97 tasks $\times$ 2 trials, intervals resample tasks. Intervals: paired bootstrap; all include zero.\end{minipage}
\caption{Accuracy of Dory1.0-4B with one loop, with four loops and full per-loop KV (run with the parallel schedule, which equals sequential decoding in exact arithmetic), and with \FL{} (reasoning mode, $T{=}1$, top-$p$ 0.95, 32K output budget). Scores in \%, differences in points; GPQA uses seed 0 (seed 1 in \cref{app:tables}); reference prefill in \cref{app:setup}. Bold: best per column.}
\label{tab:accuracy}
\end{table*}

\begin{table*}[t]
\centering
\small
\begin{tabular}{l rrr rr c}
\toprule
 & \multicolumn{3}{c}{Decode tok/s $\uparrow$} & \multicolumn{2}{c}{128K context $\downarrow$} & Passes per\\
\cmidrule(lr){2-4}\cmidrule(lr){5-6}
Variant & 1K & 32K & 128K & TTFT (s) & Mem.\ (GB) & token $\downarrow$\\
\midrule
Four loops, sequential, per-loop cache & 51 & 45 & 33 & 42.3 & 24.6 & 4\\
+ parallel decoding (full KV, 4-loop prefill)$^\ast$ & 116 & 96 & 76 & 42.3 & 24.6 & 1.03--1.13\\
+ windowed per-loop cache ($R{=}64$) & \textbf{117} & \textbf{99} & \textbf{78} & 42.2 & \textbf{13.6} & \textbf{1.03--1.10}\\
+ one-loop prompt-body prefill & \textbf{117} & 98 & 76 & \textbf{16.0} & \textbf{13.6} & 1.03--1.12\\
\midrule
\ourrow \FL{} ($R{=}4096$) & 112 & 95 & 75 & 16.1 & 14.1 & 1.07--1.14\\
\bottomrule
\end{tabular}\par\vspace{3pt}
{\raggedright\footnotesize $^\ast$ The setting of WaveFront and LoopSpec~\citep{wavefront,loopspec} (overlapped loops, per-loop cache, full-depth prefill) in the \FL{} engine, except that drafts are checked after every loop. Separate component controls at $R{=}64$: coupling through inverse-CDF sampling instead of shared Gumbel noise decodes 9--11\% slower, and disabling \texttt{torch.compile} fusion 2.0--2.5$\times$ slower.\par}
\caption{Contribution of each component on one A100 (bf16, $T{=}1$). Rows add one component at a time, with the smallest window $R=64$; the last row is \FL{} with $R=4096$. Passes: evaluations of the recurrent block (one loop over all in-flight tokens) per output token, excluding prefill; ranges span the three prompt lengths and depend on the sampled text, which differs between rows. Bold: best per column.}
\label{tab:ablation}
\end{table*}

\subsection{Speed and memory}
\label{sec:ablation}

\FL{} decodes 2.1--2.3$\times$ faster than sequential four-loop decoding and reaches about 80\% of one-loop speed at every prompt length from 1K to 128K tokens (\cref{tab:speed}). On long prompts, its time to first token matches that of one-loop prefill, and at every length it uses about 0.6\,GB more memory than one-loop decoding. \Cref{tab:ablation} adds the components one at a time: parallel decoding provides the speedup, the window brings memory down to the one-loop level, and the one-loop prefill does the same for the time to first token. Parallel decoding alone, as in WaveFront and LoopSpec, keeps four-loop memory and prefill time. Dory's own self-speculative decoding~\citep{doryreport} is also faster than four-loop decoding, but it verifies drafts with all four loops and keeps the full memory and prefill cost; \FL{} decodes 1.3--1.5$\times$ faster than it.

\subsection{Accuracy}
\label{sec:depth}

\Cref{tab:accuracy} compares \FL{} with four-loop decoding that keeps per-loop keys and values for all generated tokens. The extra loops matter: four loops score 4.7--16.6 points higher than one loop. \FL{} scores within 2.5 points of four-loop decoding on every benchmark, and no difference is significant. This includes LongBench-v2, whose long contexts are prefilled with one loop, and AIME, whose answers average 16K tokens, well beyond the 4096-token window. The single-benchmark intervals still allow losses of a few points. Pooled over the 814 items of the four non-agentic benchmarks, the difference is $-0.9$ points (95\% interval $[-3.2, 1.4]$, stratified bootstrap), so average losses above about 3 points are unlikely; we did not, however, fix a non-inferiority margin in advance. On LongBench-v2, neither shortcut alone has a significant effect (\cref{app:controls}). Running fewer loops is no substitute: in the same engine, one and two loops score 6.1 and 4.5 points below \FL{} on GPQA (sign tests $p=0.06$ and $p=0.09$), whereas four loops with \FL{} decode about as fast as two loops with full per-loop KV and use less memory (\cref{tab:depthfull}).

\subsection{Against dense models and on local hardware}
\label{sec:local}

\begin{table}[t]
\centering
\footnotesize
\setlength{\tabcolsep}{2.9pt}
\begin{tabular}{l rrrrrrr}
\toprule
 & \scriptsize Mem. & \scriptsize Speed & \scriptsize AIME & \scriptsize IFB & \multicolumn{2}{c}{\scriptsize SWE-V} & \scriptsize Bank.\\
\cmidrule(lr){6-7}
Model & \un{GB}{\downarrow} & \un{tok/s}{\uparrow} & \un{\%}{\uparrow} & \un{\%}{\uparrow} & \un{\%}{\uparrow} & \un{s}{\downarrow} & \un{\%}{\uparrow}\\
\midrule
\grp{8}{Dory1.0-4B}
$K{=}4$ & 16.8 & 49 & \textbf{88.3} & 77.7 & \textbf{53.8} & 1418 & \textbf{11.9}\\
\ourrow \FL{} & \textbf{11.7} & 105 & 87.8 & \textbf{78.0} & 52.4 & \textbf{748} & 10.8\\
\midrule
\grp{8}{Dense models}
Qwen3.5-4B & 11.9 & \textbf{141} & 84.2 & 59.3 & 46.6 & 757 & 4.1\\
Qwen3.5-9B & 21.3 & 120 & \textbf{88.3} & 68.7 & 52.6 & 871 & 4.6\\
\bottomrule
\end{tabular}
\caption{Dory1.0-4B against dense models, all measured by us on one A100-80GB. Mem.: peak memory with a 64K-token prompt; Speed: decode at an 8K prompt (Qwen in vLLM at its faster setting); AIME: AIME 2025; IFB: IFBench, prompt-level loose accuracy on the same 300 prompts with a 32K-token budget (Qwen: 12--14\% of replies hit the budget, Dory below 1\%); SWE-V: SWE-bench Verified (\% resolved of 500, mean s per issue) and Bank.: $\tau^3$ banking (\% of 194 trials), in the same agent harnesses (\cref{app:agentic}). Bold: best per column.}
\label{tab:h2h}
\end{table}

\Cref{tab:h2h} and \cref{fig:teaser} compare Dory with dense Qwen3.5 models. With \FL{}, Dory needs about as much memory as Qwen3.5-4B and half as much as Qwen3.5-9B. It matches Qwen3.5-9B on AIME 2025 and on SWE-bench Verified (difference $-0.2$ points, $[-4.8, 4.4]$), where it also takes 14\% less time per issue, and it scores 9 points above Qwen3.5-9B and 19 points above Qwen3.5-4B on IFBench. On the A100 it still generates fewer tokens per second than both dense models; its advantage is accuracy per GB and time per agent task. On banking, both Qwen models solve fewer than half as many trials, mostly because their replies are empty after reasoning (\cref{app:agentic}). Among the other models we ran, only two mixture-of-experts models score higher on AIME, and they need five to six times the memory (\cref{app:local}).

The results carry over to local runtimes and consumer hardware. In llama.cpp on the A100, \FL{} prefills a 32K-token prompt 2.3--2.4$\times$ faster than unmodified four-loop llama.cpp with 6.6--7.5\,GiB less peak memory, and decodes 1.1--2.2$\times$ faster, with the smallest gain for 4-bit weights and sampling (\cref{app:runtimes}). On an RTX 3090 (24\,GB), \FL{} decodes 2.1--2.3$\times$ faster than four-loop decoding from 1K to 64K tokens; it is faster than Qwen3.5-9B at every length with about half its memory, and in llama.cpp it is 1.4--2.6$\times$ faster than unmodified four-loop decoding. On a MacBook Air with 1K-token prompts, \FL{} in MLX decodes twice as fast as four-loop decoding and about as fast as Qwen3.5-4B (\cref{app:consumer}).

\subsection{When to use \FL{}}
\label{sec:cross}

\begin{table}[t]
\centering
\small
\setlength{\tabcolsep}{2.2pt}
\begin{tabular}{@{}l c c c c c@{}}
\toprule
Model & Loops & Agreement & Speedup & Window & Prefill\\
\midrule
Dory1.0-4B & \z4 & 0.9 & 2.2$\times$ & \yes & \yes\\
Ouro$^{a}$ & \z4 & 0.6--0.8 & 1.2--1.5$\times$ & \no & \no\\
Huginn-0125 & 32 & 0.3--0.5 & 1.5--2.1$\times$ & \yes\rlap{$^{b}$} & \no\rlap{$^{b}$}\\
\bottomrule
\end{tabular}\par\vspace{2pt}
{\raggedright\footnotesize $^a$ Agreement and speedup on Ouro-1.4B, window on Ouro-1.4B-Thinking (GSM8K), prefill teacher-forced only on Ouro-2.6B. $^b$ GSM8K only; RIPE~\citep{ripe} reports degraded outputs in other settings.\par}
\caption{When do the shortcuts apply? Agreement: teacher-forced share of tokens whose one-loop greedy prediction equals the final one (ranges over text domains). Speedup: decode throughput with \FL{} over sequential decoding in the same engine and the recommended configuration (A100; Dory: \cref{tab:speed}; Ouro and Huginn: full per-loop cache and full-depth prefill, \cref{tab:cross}). Window and prefill: \yes{} no significant accuracy loss in our tests, \no{} accuracy loss.}
\label{tab:models}
\end{table}

Parallel loop decoding is exact and speeds up every looped model we tested at batch size one (\cref{tab:models}). For a given number of loops, the gain grows with how often the prediction after one loop already equals the final one. Dory's one-loop predictions mostly match, so its speedup is large. Ouro's predictions still change at its trained depth, so it needs more than half of the sequential passes. Huginn's agreement is even lower, but with 32 loops it still saves most of its passes.

The window and the one-loop prefill, in contrast, are approximations, and each model has to be tested. A teacher-forced measurement of how strongly predictions react to stale keys and values takes seconds and separates Dory from Ouro (\cref{app:tables}). It is a first check, not a replacement for a task evaluation~\citep[cf.][]{tiltedbowl}. In our tests, Dory tolerates both shortcuts and Ouro neither, while Huginn and Inkling 2 Mini~\citep{inkling} tolerate the window but not the one-loop prefill (\cref{app:inkling}).

\section{Related work}
\label{sec:related}

Looped language models range from Universal Transformers~\citep{ut} to recent pretrained models such as Huginn~\citep{huginn}, Ouro~\citep{ouro} and Dory~\citep{dory,doryreport}. To speed up their decoding, WaveFront~\citep{wavefront} and LoopSpec~\citep{loopspec} overlap loops with exact full-depth verification and per-loop caches, building on speculative and Jacobi decoding~\citep{leviathan,chen,jacobi,lookahead}; CopyLoop, depth-asynchronous self-speculation, the Dory report and a diffusion-forcing sampler use other draft and verification schemes~\citep{copyloop,das,doryreport,geiping2025parallel}. \citet{suleymanzade2026loopedmodelsfastmultitoken} predict several tokens at once from a looped model but, unlike \FL{}, require training additional adapters. Other work targets memory and prefill: RIPE~\citep{ripe} introduced a windowed cache that reads older tokens at their final loop, LoopKV~\citep{loopkv} compresses loop caches, and phase-dependent depth~\citep{loopduet} prefills the prompt with fewer loops. \FL{} combines overlapped loops, a windowed cache and a shallow prefill in one decoder that is exact with respect to its cache, and adopts the shared-Gumbel coupling of \citet{daliri} for sampling. \Cref{tab:prior} compares the methods, and \cref{app:related} discusses them in detail.

\section{Conclusion}

With efficient inference, looped models can be the better choice for single-GPU hosting. With \FL{}, Dory1.0-4B stays within a few points of its four-loop accuracy at the memory of a dense 4B model, matches a dense 9B model on AIME 2025 and SWE-bench Verified, and handles SWE-bench issues in about half the time of four-loop decoding. The parallel decoder is exact for any looped model with deterministic, causal layers. The cache shortcuts, in contrast, depend on the model: they should be enabled only after the model has been checked, and a teacher-forced test that takes seconds is a useful first filter. We release \FL{}, its llama.cpp and MLX ports and the Lean proof of exactness with this paper.

\section*{Limitations}

Parallel loop decoding helps only at batch size one or with small batches, where decoding is limited by memory bandwidth. The cache shortcuts are model-specific: in our tests they hold on Dory, but the one-loop prefill fails on Huginn and Inkling 2 Mini and both shortcuts fail on Ouro, so each new model needs its own evaluation. Our full benchmark suite covers only Dory1.0-4B; the other models are tested on fewer tasks. Most measurements use A100 GPUs. We confirm the speed and memory results on one consumer GPU (RTX 3090) and report llama.cpp timings on CPUs. On Apple Silicon we measured only a 16\,GB MacBook Air, where 1K tokens is the longest prompt with a complete matched comparison. In llama.cpp on the A100, the decode gain with 4-bit weights and sampling is smaller (1.1--1.5$\times$). Apart from our banking and SWE-bench runs, the agentic scores of the other models in \cref{tab:card} are reported by NVIDIA. With a few hundred items per benchmark, our tests cannot exclude accuracy losses of a few points (down to $-6.6$ on GPQA). Finally, the exactness guarantee holds in exact arithmetic; in fp16 or bf16, parallel and sequential decoding can produce different outputs.

\section*{Ethical Considerations}
This paper makes looped language models cheaper to run on local hardware. Running capable models locally keeps inputs on the user's device and reduces the hardware needed for inference, but it also makes these models easier to deploy without the safeguards of hosted services. We do not train or modify models. The cache and prefill shortcuts can change outputs, and we have not evaluated whether this affects safety-relevant behavior.

\section*{Acknowledgments}
This research has been funded by the Federal Ministry of Education and Research of Germany and the state of North-Rhine Westphalia as part of the Lamarr Institute for Machine Learning and Artificial Intelligence.

\bibliography{refs}

@article{huginn,
  title   = {Scaling up Test-Time Compute with Latent Reasoning: A Recurrent Depth Approach},
  author  = {Geiping, Jonas and McLeish, Sean and Jain, Neel and Kirchenbauer, John and Singh, Siddharth and Bartoldson, Brian R. and Kailkhura, Bhavya and Bhatele, Abhinav and Goldstein, Tom},
  journal = {arXiv preprint arXiv:2502.05171},
  year    = {2025}
}

@article{ouro,
  title   = {Scaling Latent Reasoning via Looped Language Models},
  author  = {Zhu, Rui-Jie and others},
  journal = {arXiv preprint arXiv:2510.25741},
  year    = {2025}
}

@misc{dory,
  title        = {{NVIDIA-Nemotron-Labs-Dory1.0-4B} Model Card},
  author       = {{NVIDIA}},
  year         = {2026},
  howpublished = {\url{https://huggingface.co/nvidia/NVIDIA-Nemotron-Labs-Dory1.0-4B-BF16}}
}

@misc{inkling,
  title        = {Inkling 2 Mini},
  author       = {{Thinking Machines Lab}},
  year         = {2026},
  howpublished = {\url{https://thinkingmachines.ai/news/inkling-2-mini/}}
}

@misc{inklingvarloop,
  title        = {{TML-d24-varloop-research} Model Card},
  author       = {{Thinking Machines Lab}},
  year         = {2026},
  howpublished = {\url{https://huggingface.co/thinkingmachines/TML-d24-varloop-research}}
}

@techreport{doryreport,
  author      = {Fishman, Maxim and Sun, Simeng and Acharya, Shantanu and Ladhak, Faisal and Chmiel, Brian and Akle Serano, Santiago and Banner, Ron and Ginsburg, Boris and Puvvada, Krishna C.},
  title       = {{Dory1.0-4B}: A Looped Normalized-{GPT}},
  institution = {NVIDIA},
  type        = {Technical report},
  number      = {arXiv:2611.03998},
  year        = {2026},
  url         = {https://arxiv.org/abs/2611.03998}
}

@article{wavefront,
  title   = {{WaveFront} Decoding: Parallelized Self-Speculative Decoding for Looped Language Models},
  author  = {Ha, Hyeongju and Kim, Jae-Joon},
  journal = {arXiv preprint arXiv:2609.23033},
  year    = {2026}
}

@article{loopspec,
  title   = {{LoopSpec}: Pipelined Self-Speculative Decoding for Looped Transformers},
  author  = {Cho, SangLyul and Cui, Langqing and Kim, Sehoon and Han, Dongsu and Han, Insu},
  journal = {arXiv preprint arXiv:2609.17184},
  year    = {2026}
}

@article{copyloop,
  title   = {{CopyLoop}: Fast Looped Transformer Decoding via Context Copying and Shallow Screening},
  author  = {Du, Wenyu and Chung, Stephen},
  journal = {arXiv preprint arXiv:2610.38822},
  year    = {2026}
}

@article{cdb,
  title   = {Depth-adaptive Inference of Looped Language Models via Continuous Depth Batching},
  author  = {Schwethelm, Kristian and Rueckert, Daniel and Kaissis, Georgios},
  journal = {arXiv preprint arXiv:2608.09444},
  year    = {2026}
}

@article{loopduet,
  title   = {Not All Loops Cost the Same: Phase-Dependent Depth for Serving Looped Transformers},
  author  = {Du, Zhixu and Cheng, Yuhan and Li, Hai and Chen, Yiran},
  journal = {arXiv preprint arXiv:2611.07211},
  year    = {2026}
}

@article{loopkv,
  title   = {{LoopKV}: Loop-Aware {KV} Cache Compression for Serving Looped Transformers},
  author  = {Zhou, Tianle and Zhang, Yang and Wu, Tianyu and Wang, Zhuohan and Nixon, William and Yang, Juncheng},
  journal = {arXiv preprint arXiv:2611.04137},
  year    = {2026}
}

@article{tiltedbowl,
  title   = {A Tilted Bowl Is Not a Slippery Slope: Compressing Looped Models},
  author  = {Kolawole, Steven and Jim, Pearse and Busoye, Opegbemi M. and Bagai, Glory and Smith, Virginia},
  journal = {arXiv preprint arXiv:2609.39277},
  year    = {2026}
}

@article{plt,
  title   = {Parallel Loop Transformer for Efficient Test-Time Computation Scaling},
  author  = {Wu, Bohong and Chen, Mengzhao and Luo, Xiang and Yan, Shen and Yu, Qifan and Xia, Fan and Zhang, Tianqi and Zhan, Hongrui and Zhong, Zheng and Zhou, Xun and Qiao, Siyuan and Bin, Xingyan},
  journal = {arXiv preprint arXiv:2510.24824},
  year    = {2025}
}

@article{speed,
  title   = {{SPEED}: Speculative Pipelined Execution for Efficient Decoding},
  author  = {Hooper, Coleman and Kim, Sehoon and Mohammadzadeh, Hiva and Genc, Hasan and Keutzer, Kurt and Gholami, Amir and Shao, Sophia},
  journal = {arXiv preprint arXiv:2310.12072},
  year    = {2023}
}

@article{fastdllm,
  title   = {Fast-{dLLM}: Training-free Acceleration of Diffusion {LLM} by Enabling {KV} Cache and Parallel Decoding},
  author  = {Wu, Chengyue and Zhang, Hao and Xue, Shuchen and Liu, Zhijian and Diao, Shizhe and Zhu, Ligeng and Luo, Ping and Han, Song and Xie, Enze},
  journal = {arXiv preprint arXiv:2505.22618},
  year    = {2025}
}

@inproceedings{leviathan,
  title     = {Fast Inference from Transformers via Speculative Decoding},
  author    = {Leviathan, Yaniv and Kalman, Matan and Matias, Yossi},
  booktitle = {International Conference on Machine Learning},
  year      = {2023}
}

@article{chen,
  title   = {Accelerating Large Language Model Decoding with Speculative Sampling},
  author  = {Chen, Charlie and Borgeaud, Sebastian and Irving, Geoffrey and Lespiau, Jean-Baptiste and Sifre, Laurent and Jumper, John},
  journal = {arXiv preprint arXiv:2302.01318},
  year    = {2023}
}

@inproceedings{jacobi,
  title     = {Accelerating Transformer Inference for Translation via Parallel Decoding},
  author    = {Santilli, Andrea and Severino, Silvio and Postolache, Emilian and Maiorca, Valentino and Mancusi, Michele and Marin, Riccardo and Rodol{\`a}, Emanuele},
  booktitle = {Annual Meeting of the Association for Computational Linguistics},
  year      = {2023}
}

@inproceedings{lookahead,
  title     = {Break the Sequential Dependency of {LLM} Inference Using Lookahead Decoding},
  author    = {Fu, Yichao and Bailis, Peter and Stoica, Ion and Zhang, Hao},
  booktitle = {International Conference on Machine Learning},
  year      = {2024}
}

@inproceedings{ut,
  title     = {Universal Transformers},
  author    = {Dehghani, Mostafa and Gouws, Stephan and Vinyals, Oriol and Uszkoreit, Jakob and Kaiser, {\L}ukasz},
  booktitle = {International Conference on Learning Representations},
  year      = {2019}
}

@inproceedings{vllm,
  title     = {Efficient Memory Management for Large Language Model Serving with {PagedAttention}},
  author    = {Kwon, Woosuk and Li, Zhuohan and Zhuang, Siyuan and Sheng, Ying and Zheng, Lianmin and Yu, Cody Hao and Gonzalez, Joseph E. and Zhang, Hao and Stoica, Ion},
  booktitle = {Symposium on Operating Systems Principles},
  year      = {2023}
}

@article{ripe,
  title   = {Recency Is the Wrong Axis: A Negative Result on Windowed Deepest-Plane {KV} Caching in Looped Language Models},
  author  = {Lu, Dezhen and Li, Runguo and Ni, Zixiang and Tang, Yuchen and Kong, Xingquan and Yang, Jiaxing and Guo, Jiarui},
  journal = {arXiv preprint arXiv:2610.34436},
  year    = {2026}
}

@article{das,
  title   = {Shallow Queries, Mature Values: Depth-Asynchronous Self-Speculation for Looped Transformers},
  author  = {Li, Guanghao and Su, Zihan and Yu, Hao and Jiang, Jinyang and Ren, Tao and Li, Zehao and Lu, Feng and Tang, Ming and Yuan, Chun},
  journal = {arXiv preprint arXiv:2609.34538},
  year    = {2026}
}

@article{daliri,
  title   = {Coupling without Communication and Drafter-Invariant Speculative Decoding},
  author  = {Daliri, Majid and Musco, Christopher and Suresh, Ananda Theertha},
  journal = {arXiv preprint arXiv:2408.07978},
  year    = {2024}
}

@article{geiping2025parallel,
  title={Efficient Parallel Samplers for Recurrent-Depth Models and Their Connection to Diffusion Language Models},
  author={Geiping, Jonas and Yang, Xinyu and Su, Guinan},
  journal={arXiv preprint arXiv:2510.14961},
  year={2025}
}

@article{berghaus2026typed,
  title={Extending Reasoning in Typed Decision Models via Looping},
  author={Berghaus, David and Zela, Arber and Shomali, Behzad and Frey, Markus and Ali, Mehdi and Sifa, Rafet and Cevher, Volkan},
  year={2026},
  journal={arXiv preprint arXiv:2611.07736}
}

@article{zela2026spherical,
  title={Spherical Fixed-Point Reasoners: Adaptive Loop Halting on the Hypersphere},
  author={Zela, Arber and Maranjyan, Artavazd and Puigdemont, Pol and Berghaus, David and Boreiko, Valentyn and Cevher, Volkan},
  year={2026},
  journal={arXiv preprint arXiv:2610.25646}
}

@article{shomali2026loopmtp,
  title={{LoopMTP}: A Looped Transformer Guided by Latent Multi-Token Prediction},
  author={Shomali, Behzad and Frey, Markus and Berghaus, David and Koehler, Joachim and Ali, Mehdi},
  year={2026},
  journal={arXiv preprint arXiv:2608.03624}
}

@inproceedings{frey2026adaptive,
  title={Adaptive Loops and Memory in Transformers: Think Harder or Know More?},
  author={Frey, Markus and Shomali, Behzad and Bashir, Ali Hamza and Berghaus, David and Koehler, Joachim and Ali, Mehdi},
  booktitle={ICLR 2026 Workshop on Latent \& Implicit Thinking},
  year={2026},
  note={arXiv:2603.08391}
}

@article{gpqa,
  title   = {{GPQA}: A Graduate-Level Google-Proof {Q\&A} Benchmark},
  author  = {Rein, David and Hou, Betty Li and Stickland, Asa Cooper and Petty, Jackson and Pang, Richard Yuanzhe and Dirani, Julien and Michael, Julian and Bowman, Samuel R.},
  journal = {arXiv preprint arXiv:2311.12022},
  year    = {2023}
}

@article{ifbench,
  title   = {Generalizing Verifiable Instruction Following},
  author  = {Pyatkin, Valentina and Malik, Saumya and Graf, Victoria and Ivison, Hamish and Huang, Shengyi and Dasigi, Pradeep and Lambert, Nathan and Hajishirzi, Hannaneh},
  journal = {arXiv preprint arXiv:2507.02833},
  year    = {2025}
}

@article{longbenchv2,
  title   = {{LongBench v2}: Towards Deeper Understanding and Reasoning on Realistic Long-context Multitasks},
  author  = {Bai, Yushi and Tu, Shangqing and Zhang, Jiajie and Peng, Hao and Wang, Xiaozhi and Lv, Xin and Cao, Shulin and Xu, Jiazheng and Hou, Lei and Dong, Yuxiao and Tang, Jie and Li, Juanzi},
  journal = {arXiv preprint arXiv:2412.15204},
  year    = {2024}
}

@article{gsm8k,
  title   = {Training Verifiers to Solve Math Word Problems},
  author  = {Cobbe, Karl and Kosaraju, Vineet and Bavarian, Mohammad and Chen, Mark and Jun, Heewoo and Kaiser, Lukasz and Plappert, Matthias and Tworek, Jerry and Hilton, Jacob and Nakano, Reiichiro and Hesse, Christopher and Schulman, John},
  journal = {arXiv preprint arXiv:2110.14168},
  year    = {2021}
}

@inproceedings{swebench,
  title     = {{SWE}-bench: Can Language Models Resolve Real-World {GitHub} Issues?},
  author    = {Jimenez, Carlos E. and Yang, John and Wettig, Alexander and Yao, Shunyu and Pei, Kexin and Press, Ofir and Narasimhan, Karthik},
  booktitle = {International Conference on Learning Representations},
  year      = {2024}
}

@inproceedings{sweagent,
  title     = {{SWE}-agent: Agent-Computer Interfaces Enable Automated Software Engineering},
  author    = {Yang, John and Jimenez, Carlos E. and Wettig, Alexander and Lieret, Kilian and Yao, Shunyu and Narasimhan, Karthik and Press, Ofir},
  booktitle = {Advances in Neural Information Processing Systems},
  year      = {2024}
}

@article{tau2bench,
  title   = {$\tau^2$-Bench: Evaluating Conversational Agents in a Dual-Control Environment},
  author  = {Barres, Victor and Dong, Honghua and Ray, Soham and Si, Xujie and Narasimhan, Karthik},
  journal = {arXiv preprint arXiv:2506.07982},
  year    = {2025}
}

@inproceedings{pg19,
  title     = {Compressive Transformers for Long-Range Sequence Modelling},
  author    = {Rae, Jack W. and Potapenko, Anna and Jayakumar, Siddhant M. and Hillier, Chloe and Lillicrap, Timothy P.},
  booktitle = {International Conference on Learning Representations},
  year      = {2020}
}

@article{ruler,
  title   = {{RULER}: What's the Real Context Size of Your Long-Context Language Models?},
  author  = {Hsieh, Cheng-Ping and Sun, Simeng and Kriman, Samuel and Acharya, Shantanu and Rekesh, Dima and Jia, Fei and Zhang, Yang and Ginsburg, Boris},
  journal = {arXiv preprint arXiv:2404.06654},
  year    = {2024}
}

@misc{llamacpp,
  title        = {llama.cpp},
  author       = {Gerganov, Georgi and others},
  year         = {2023},
  howpublished = {\url{https://github.com/ggml-org/llama.cpp}}
}

@misc{mlx,
  title        = {{MLX}: Efficient and Flexible Machine Learning on {Apple} Silicon},
  author       = {Hannun, Awni and Digani, Jagrit and Katharopoulos, Angelos and Collobert, Ronan},
  year         = {2023},
  howpublished = {\url{https://github.com/ml-explore/mlx}}
}

@inproceedings{lean4,
  title     = {The {Lean} 4 Theorem Prover and Programming Language},
  author    = {de Moura, Leonardo and Ullrich, Sebastian},
  booktitle = {International Conference on Automated Deduction (CADE)},
  year      = {2021}
}

@inproceedings{mathlib,
  title     = {The {Lean} Mathematical Library},
  author    = {{The mathlib Community}},
  booktitle = {Proceedings of the 9th ACM SIGPLAN International Conference on Certified Programs and Proofs},
  year      = {2020}
}

@misc{qwen35,
  title        = {{Qwen3.5} Model Cards ({Qwen3.5-4B}, {Qwen3.5-9B})},
  author       = {{Qwen Team}},
  year         = {2026},
  howpublished = {\url{https://huggingface.co/Qwen/Qwen3.5-9B}}
}

@misc{qwen36,
  title        = {{Qwen3.6-35B-A3B} Model Card},
  author       = {{Qwen Team}},
  year         = {2026},
  howpublished = {\url{https://huggingface.co/Qwen/Qwen3.6-35B-A3B}}
}

@misc{gemma4,
  title        = {{Gemma 4} Model Cards},
  author       = {{Gemma Team}},
  year         = {2026},
  howpublished = {\url{https://huggingface.co/google/gemma-4-12B-it}}
}

@misc{suleymanzade2026loopedmodelsfastmultitoken,
      title={Looped Models are Fast Multi-Token Predictors},
      author={Ayhan Suleymanzade and Sean McLeish and Sehoon Kim and Jinwoo Kim and Antoine Bosselut},
      year={2026},
      eprint={2611.33896},
      archivePrefix={arXiv},
      primaryClass={cs.LG},
      url={https://arxiv.org/abs/2611.33896},
}

\newpage
\appendix
\renewcommand{\topfraction}{0.95}\renewcommand{\dbltopfraction}{0.8}\renewcommand{\textfraction}{0.05}\renewcommand{\floatpagefraction}{0.85}\renewcommand{\dblfloatpagefraction}{0.85}\setcounter{topnumber}{4}\setcounter{dbltopnumber}{2}\setcounter{totalnumber}{6}
\section{Algorithm, example and sampling coupling}
\label{app:alg}

\paragraph{Example.} Let $K=W=4$ and let the window hold $a$ at position $L$ after three loops, its successor $b$ after two, $c$ after one and $d$ after none. One pass gives each token one more loop. Now $a$ has finished, and its final prediction for position $L{+}1$ is emitted. If it equals $b$, then $b$ becomes the oldest token, with three loops done; if it does not, $b$ is replaced by that prediction with zero loops, and $c$ and $d$ are discarded. Likewise, if $b$ survives and its prediction after its third loop differs from $c$, then $c$ is replaced and $d$ discarded. At most one token finishes per pass, so a correct draft saves up to $K{-}1$ passes, and replacing a draft discards its work and that of all later drafts.

\begin{algorithm}[!ht]
\caption{One step of parallel loop decoding}
\label{alg:wave}
\begin{algorithmic}[1]
\REQUIRE prefill and committed generated positions up to $L{-}1$ (keys and values final); in-flight tokens $y_0,\dots,y_{n-1}$, $1\le n\le W$, at positions $L,\dots,L{+}n{-}1$ with completed loop counts $K > c_0 > \dots > c_{n-1} \ge 0$; $y_0$ has already been emitted
\STATE run $E$, one loop of $F$ (token $i$ at loop $c_i{+}1$, reading $\mathcal{C}$ of \cref{eq:cache}) and $D$ on all $n$ tokens in one pass; $c_i \gets c_i + 1$
\STATE $h_{L+i} \gets \textsc{Sample}(\text{logits}_i,\ L{+}i{+}1)$ for all $i$ \COMMENT{prediction for position $L{+}i{+}1$}
\FOR{$i = 0,\dots,n-2$}
  \IF{$h_{L+i} \ne y_{i+1}$}
    \STATE $y_{i+1}\gets h_{L+i}$;\ $c_{i+1}\gets 0$;\ $n \gets i{+}2$; \textbf{break} \COMMENT{replace, discard later tokens}
  \ENDIF
\ENDFOR
\IF{$c_0 = K$}
  \STATE certify $y_0$ and the final keys and values written in this pass; emit $h_L$ \COMMENT{the final sample for $L{+}1$}
  \STATE remove $y_0$ and shift the window ($n \gets n{-}1$); $L \gets L{+}1$; \textbf{if} $n=0$ \textbf{then} $(y_0,c_0)\gets(h_{L-1},0)$, $n\gets1$
\ENDIF
\IF{$n < W$ and $c_{n-1}\ge 1$}
  \STATE append $(h_{L+n-1}, 0)$ \COMMENT{draft the next token}
\ENDIF
\end{algorithmic}
\end{algorithm}

\paragraph{Coupling versus rejection sampling.} LoopSpec~\citep{loopspec} obtains lossless sampling differently, with speculative-sampling style rejection and residual distributions, which makes the output equal in distribution. The coupling gives a stronger property, the same token sequence as sequential decoding for the same random field, and needs no probabilistic accept/reject step (a draft that disagrees is still replaced). It does not maximize agreement. Rejection sampling accepts a one-loop draft with probability $1-\mathrm{TV}$, where TV is the total variation distance between the one-loop and four-loop distributions, which on Dory's own sampled GPQA answers (16 answers, 33K tokens) is 92.7\%, against 91.6\% for the Gumbel coupling. With $R=64$ at $T=1$, the Gumbel coupling decodes 10--13\% faster than coupling through inverse-CDF sampling with a shared uniform (\cref{tab:ablation}).

\section{Extended related work}
\label{app:related}

\paragraph{Looped and recurrent-depth language models.} Weight-shared depth goes back to Universal Transformers~\citep{ut}. Recent looped language models train it at scale with fixed or adaptive depth: Huginn~\citep{huginn}, Ouro~\citep{ouro} and Dory~\citep{dory,doryreport}. Related work studies adaptive halting on the hypersphere~\citep{zela2026spherical}, the trade-off between adaptive loops and added memory~\citep{frey2026adaptive}, and looping to extend reasoning in typed decision models~\citep{berghaus2026typed}. Work on their inference covers early exit and adaptive depth, caches, depth allocation and pipelined decoding, discussed below.

\paragraph{Parallel and pipelined decoding of looped models.} Our method builds on speculative decoding~\citep{leviathan,chen}, Jacobi and lookahead decoding~\citep{jacobi,lookahead} and early-exit pipelining~\citep{speed}; Fast-dLLM~\citep{fastdllm} combines approximate caching with parallel decoding for diffusion models, and PLT~\citep{plt} trains loops that run in parallel, and LoopMTP~\citep{shomali2026loopmtp} trains a looped transformer with latent multi-token prediction, another way to produce several tokens per step. For pretrained looped models, the diffusion-forcing sampler of \citet{geiping2025parallel} first overlapped the recurrence of consecutive positions; it freezes positions by a threshold on the change of their latent state and shares one latest-state cache across depths, so its outputs differ from sequential decoding (4.4--5$\times$ faster on Huginn than an unoptimized sequential baseline), without an exactness guarantee or a cheaper prefill. The Dory report drafts with one loop and verifies blocks with four~\citep{doryreport}, which we compare against in \cref{tab:speed}. WaveFront~\citep{wavefront} is exact with per-loop caches and approximate with shared ones; LoopSpec~\citep{loopspec} drafts from two depths and is lossless in distribution; CopyLoop~\citep{copyloop} adds drafts copied from the context; depth-asynchronous self-speculation~\citep{das} verifies with a separate full-depth pass; continuous depth batching~\citep{cdb} schedules loops across requests. Coupling drafts and final samples through shared Gumbel noise comes from drafter-invariant speculative decoding~\citep{daliri}, with a separate draft model. \Cref{tab:prior} summarizes the differences.

\paragraph{Caches and depth allocation for looped models.} RIPE~\citep{ripe} introduced a windowed cache that reads older tokens at their final loop, proved its consistency under block verification and reported that it degrades outputs on Ouro and Huginn. LoopKV~\citep{loopkv} compresses loop caches for serving, including on Dory, and phase-dependent depth~\citep{loopduet} gives the prompt fewer loops than the answer. \citet{tiltedbowl} relate the convergence of the loop iterates to robustness under weight compression.

\section{\texorpdfstring{Proof of \cref{thm:exact}}{Proof of Theorem 2}}
\label{app:proof}

\begin{theorem}
\label{thm:exact}
Fix $K\ge1$, $R\ge W\ge 1$, ring buffers holding at least $R+W$ positions per loop, and a prefill result $B$ (prompt, depths, final keys and values, the loop-$j$ entries of deep prompt tokens that decoding can read, and the last prompt logits). Assume that the parallel pass and the sequential reference evaluate the same deterministic, causal per-token layer maps with the same masks, that ties are broken deterministically, and that a token's initial recurrent state is a fixed function of its input representation, its position and fixed auxiliary randomness, reused on retries. In exact arithmetic, \cref{alg:wave} emits the same tokens as sequential decoding that extends $B$ under \cref{eq:cache}, with greedy decoding and with \textup{\textsc{Sample}} for every fixed noise field; this holds also when drafting is delayed or suppressed. If $B$, the parameters and the auxiliary randomness are independent of an ideal field of independent standard Gumbel variables, $T>0$ and $0<\alpha\le1$, the emitted sequence has the law of standard temperature/top-$p$ sampling for that reference. Every finite prefix of the reference is emitted in finite time.
\end{theorem}

\begin{proof}[Proof sketch]
Induction over decoding steps with the invariant that every in-flight token with positive loop count holds the state sequential decoding would compute if the current window tokens, drafts included, were the true prefix; only the oldest token is guaranteed to lie on the true continuation. Strictly decreasing loop counts ensure that the loop-$j$ entries a token reads from in-flight predecessors already exist; $R\ge W$ ensures that final-cache reads only touch committed tokens; replacement discards every dependent cell. The oldest token is never replaced, so one token commits at least every $K$ passes. Equality for every fixed table of random scores (pathwise) transfers the distribution of the causal sequential reference, which the Gumbel-max lemma identifies with top-$p$ sampling.
\end{proof}

\paragraph{Machine-checked proof.} Our repository contains a Lean~4 formalization of \cref{thm:exact} with Mathlib; it contains no admitted lemmas and uses only Lean's standard axioms. Pathwise: for any deterministic causal $E$, $F$, $D$ and any fixed selection function of logits and position, every commit emits the reference token at the next position, emissions are in order and without duplicates, a commit occurs within every $K$ passes, and this holds for every schedule of delayed or suppressed drafts; ring buffers of $R+W-2$ slots per loop suffice for $W\ge2$ (and $R$ for $W=1$); the proof below uses the implemented $R+W$ slots. Distributional: for an ideal field of independent standard Gumbel variables, the parallel and the sequential decoder have the same law on token sequences, namely the autoregressive temperature/top-$p$ law; the Gumbel-max lemma itself is proved from Mathlib's exponential distribution. Hash-based pseudorandom noise and floating-point behaviour are outside the formalization.

\paragraph{Invalidation and pass context.} On a replacement, the replaced token's recurrent state is discarded, its loop count is reset to zero and the live window ends at it; ring cells written by discarded or replaced tokens may survive physically, so an in-flight predecessor's loop-$j$ entry is readable only if it belongs to the current live token and $j$ is within that token's completed count at the start of the pass, not merely if its position tag matches. Within a pass, recurrent attention reads a pass-start view of the live loop planes; final-cache entries come only from the prompt or committed positions. The output block may use mixed-depth context for the predictions of younger tokens, which are proposals, while the final prediction of the oldest in-flight token (the \emph{head}) uses committed output-block entries; the head's final keys and values are published only when it commits. A prediction appended as a draft after a commit must come from the pass that just finished, for the absolute position following the surviving tail.

\paragraph{Reference.} Let the prompt occupy positions $0,\dots,P-1$ and fix the prefill result $B$ of the theorem. Prompt entries in $B$ are boundary data; they are not recomputed with the decoding recurrence, and the theorem says nothing about how faithfully prefill computed them. All generated positions have depth $K$. The sequential reference starts with $y^\ast_P=\textsc{Sample}(\ell_{P-1},P)$, where $\ell_{P-1}$ are the last prompt logits in $B$, and for every later generated position runs $E$, all $K$ loops of $F$ and $D$, using \cref{eq:cache} in recurrent attention and causal attention in the input and output blocks. For a token sequence $z$ that extends the prompt, write $s^{(j)}_p(z)$ and $\kappa^{(j)}_p(z)$ for the state after loop $j$ and the keys and values written at generated position $p$. By causality both depend only on $z_{\le p}$ (and on $B$).

\paragraph{Invariant.} At the start of every step, with window $y_0,\dots,y_{n-1}$ at positions $L,\dots,L{+}n{-}1$ and $z=(y^\ast_{<L}, y_0,\dots,y_{n-1})$:
(I1) every position before $L$ carries the reference token; its final keys and values in every attention layer, and every loop-$j$ entry that decoding can still read, equal the reference values or the boundary data in $B$; and $y_0=y^\ast_L$;
(I2) $1\le n\le W$ and $K>c_0>c_1>\dots>c_{n-1}\ge 0$;
(I3) for every $i$ with $c_i>0$, the stored state of token $i$ is $s^{(c_i)}_{L+i}(z)$, and its retained loop-$j$ entries equal $\kappa^{(j)}_{L+i}(z)$ for $1\le j\le c_i$. A token with $c_i=0$ has no live state or loop planes; its state buffer is ignored and initialized on the next pass from its input representation and position.
Initially $L=P$ and the window is $(y^\ast_P)$ with count 0; I1 holds by the definition of $B$, and I2 and I3 hold trivially.

\paragraph{Writes never reach a readable slot.} The window never extends beyond $L+W-1$, and $L$ never decreases, so every position written so far, including tokens later discarded, is at most $L+W-1$. A loop-$j$ read of position $u$ by a query at $t\ge L$ requires $t-u<R$, so $u>t-R$, and with ring capacity $R_c\ge R+W$ slots and slot $u \bmod R_c$, a later position sharing $u$'s slot is at least $u+R_c>t-R+R+W\ge L+W$. Hence no written position aliases a readable entry. For sliding-window layers the same argument holds with $\min(R,1024)$.

\paragraph{The pass computes reference values.} Token $i$ computes loop $c_i{+}1$ from its own state (by I3, or freshly initialized if $c_i=0$), its input representation, which depends only on the token prefix and is therefore a reference value, and the entries of earlier positions $u$ prescribed by \cref{eq:cache}. (a) $u=L{+}i'$ is in flight, $i'<i$: by I2, $c_{i'}\ge c_i{+}1$, so the loop-$(c_i{+}1)$ entry exists by I3, and the predecessor writes a different loop plane in this pass. (b) $u<L$ and the rule asks for a loop entry ($d_u=K$, $t-u<R$): it is a reference value by I1 and has not been overwritten by the previous paragraph. (c) The rule asks for a final entry. Either $d_u<K$, so $u$ is a shallow prompt token and in $B$; or $d_u=K$ and $t-u\ge R$, so $u\le L+i-R\le L+W-1-R<L$ because $R\ge W$, and $u$ is committed. A replaced or discarded position re-enters with count 0, so by I2 no successor reads its loop-$j$ plane before the new token has rewritten it. Therefore each token with a new count $c_i{+}1$ holds $s^{(c_i+1)}_{L+i}(z)$ and has written $\kappa^{(c_i+1)}_{L+i}(z)$. Predictions of non-head tokens may involve output-block attention to in-flight predecessors at mixed depths; they are deterministic proposals and need not equal any reference logits. For the head, once $c_0=K$, all earlier positions are committed, so its input and output blocks read reference values and its logits equal the reference logits; with the noise of position $L{+}1$, $h_L=y^\ast_{L+1}$.

\paragraph{Jacobi check and drafting.} The check compares predictions from this pass against the window from left to right and stops at the first mismatch, at token $i{+}1$. Tokens $0,\dots,i$ are unchanged and, by causality, keep their reference values for the new $z$; the replaced token has count 0, below $c_i\ge1$; all later tokens are discarded. A draft is appended with count 0 only after a token with count at least one and only if $n<W$. I2 and I3 are preserved.

\paragraph{Commit.} Before the pass $c_1\le K-2$, so after it only the head can have count $K$. If $c_0=K$, the keys and values written by the head in this pass are reference values. If $n\ge2$, the check at $i=0$ has made $y_1=h_L=y^\ast_{L+1}$; if $n=1$, the new window is $(h_L,0)$. In both cases the new head is $y^\ast_{L+1}$ and its retained state is a reference value, so I1 holds after $L\gets L{+}1$, and the new head's count is at most $K-1$. A draft appended after a commit preserves I2 and I3 as above.

\paragraph{Progress.} The head is never replaced and advances once per pass, so it completes within $K$ passes. Every finite prefix of the reference is therefore emitted in finite time, and for a length limit or an end-of-sequence or other prefix-determined stopping rule both procedures return the same sequence. Suppressing or delaying drafts only removes appends and does not affect the argument.

\paragraph{Distribution.} Fix $B$, the parameters and the auxiliary randomness, and work under the conditional law in which the noise field consists of independent standard Gumbel variables $g_{r,v}$; the vocabulary is finite and nonempty, logits are real, $T>0$ and $0<\alpha\le1$. The first generated token uses the last prefill logits and noise row $P$. For $p\ge P$, the sequential prefix through $p$ and the next logits $z$ are measurable with respect to $\mathcal F_p=\sigma(g_{r,v}: r\le p)$, and row $p+1$ is independent of $\mathcal F_p$. Rank the unperturbed probabilities $\mathrm{softmax}(z/T)$ with the fixed vocabulary order for ties and take the shortest prefix whose mass reaches $\alpha$; Gumbel-max on that nucleus gives token $v$ probability $\exp(z_v/T)/\sum_{u\in\mathcal V(z)}\exp(z_u/T)$ inside the nucleus and zero outside. The product of these transition probabilities gives the probability of every finite prefix and determines the sequence law, which is the autoregressive top-$p$ law. Pathwise equality for the shared field transfers this law to the parallel decoder, whose draft history may already depend on future noise.

\section{Additional controls}
\label{app:controls}
\begin{table*}[tp]
\centering
\small
\setlength{\tabcolsep}{4.5pt}
\begin{tabular}{ll cc rr c c}
\toprule
 & & \multicolumn{2}{c}{Passes per token $\downarrow$} & \multicolumn{2}{c}{Decode tok/s $\uparrow$} & & \\
\cmidrule(lr){3-4}\cmidrule(lr){5-6}
Task & Cache, prompt prefill & Every loop & Full depth & Every loop & Full depth & Rate ratio & $\Delta$ time (s)\\
\midrule
\multirow{2}{*}{GPQA} & Full KV, 4 loops & \ours\textbf{1.15} & 1.27 & \ours\textbf{102} & 92 & 1.11 \ci{1.09, 1.12} & $-29$ \ci{-44, -16}\\
 & $R{=}4096$, 1-loop body & \ours\textbf{1.14} & 1.26 & \ours\textbf{105} & 95 & 1.10 \ci{1.10, 1.11} & $-27$ \ci{-43, -12}\\
\midrule
\multirow{2}{*}{AIME} & Full KV, 4 loops & \ours\textbf{1.11} & 1.22 & \ours\textbf{106} & 96 & 1.10 \ci{1.09, 1.12} & $-18$ \ci{-46, +12}\\
 & $R{=}4096$, 1-loop body & \ours\textbf{1.11} & 1.20 & \ours\textbf{108} & 100 & 1.08 \ci{1.07, 1.09} & $-16$ \ci{-30, -3}\\
\bottomrule
\end{tabular}
\caption{Scheduler control: checking drafts after every loop versus only at full depth (natural-length greedy bf16 answers, 50 GPQA-Diamond and 20 AIME 2025 prompts, same engine and output cap). Shaded: checking after every loop, as in \FL{}. Bold: better schedule. Rate ratio and $\Delta$ time per answer: every-loop relative to full-depth checking, 95\% paired bootstrap over prompts.}
\label{tab:sched}
\end{table*}
\begin{table*}[tp]
\centering
\small
\setlength{\tabcolsep}{4pt}
\begin{tabular}{l ccc ccc c}
\toprule
 & \multicolumn{3}{c}{Accuracy (\%) $\uparrow$} & \multicolumn{3}{c}{Decode tok/s $\uparrow$} & Peak GB $\downarrow$\\
\cmidrule(lr){2-4}\cmidrule(lr){5-7}\cmidrule(lr){8-8}
Variant & GPQA (198) & AIME (30) & LongBench (24) & GPQA & AIME & LongBench & LongBench\\
\midrule
\grp{8}{\FL{} engine}
$K{=}1$, sequential & 68.2 & 73.3 & 33.3 & \textbf{133} & \textbf{133} & \textbf{111} & \textbf{14.4}\\
$K{=}2$, parallel, full KV & 69.7 & 83.3 & 33.3 & 120 & 120 & \z95 & 21.8\\
$K{=}3$, parallel, full KV & 73.7 & \textbf{93.3} & 29.2 & 115 & 115 & \z84 & 25.0\\
$K{=}4$, parallel, full KV & 73.2 & 80.0 & 33.3 & 111 & 110 & \z77 & 28.2\\
\ourrow \FL{} ($K{=}4$) & \textbf{74.2} & 86.7 & 29.2 & 110 & 110 & \z92 & 15.0\\
\midrule
\grp{8}{vLLM}
$K{=}2$, per-loop KV & 71.7 & 83.3 & 33.3 & \z83 & \z84 & \z66 & 26.0\\
$K{=}3$, per-loop KV & 70.2 & 83.3 & 33.3 & \z62 & \z63 & \z49 & 32.2\\
$K{=}4$, last-loop KV & 72.2 & 86.7 & \textbf{41.7} & \z50 & \z50 & \z39 & 19.7\\
\bottomrule
\end{tabular}
\caption{Loop-count controls for Dory. Accuracy (\%), one sample per item and the item index as seed, $T{=}1$, top-$p$ 0.95, 32K-token budget, bf16 (cap hits count as wrong). Upper block: \FL{} engine with the same sampler; $K{=}1$ sequential, $K{=}2$ to $K{=}4$ parallel with full per-loop KV and prefill at their own depth. Lower block: native vLLM runs. Decode speed (tokens/s) on eight prompts per task and peak memory on the LongBench prompts, batch one, 512 generated tokens. Bold: best per column.}
\label{tab:depthfull}
\end{table*}

\paragraph{Scheduler.} \Cref{tab:sched} compares checking drafts after every loop with checking them only at full depth, as in WaveFront, in the same engine with the same kernels, cache, prefill, sampler and output budget (A100, bf16, greedy, 50 GPQA-Diamond and 20 AIME 2025 prompts at natural length). Both schedules reproduce sequential decoding in all 55{,}296 fp32 token comparisons, under full per-loop KV with four-loop prefill and under the default window with one-loop prefill. Every-loop checking needs fewer passes per token at the same cost per pass. In bf16 the continuations differ, so end-to-end times also reflect different answer lengths; on fixed-length 512-token runs at 8K and 32K tokens the decode gain is 5--11\%.

\paragraph{Separating the cache shortcuts on LongBench-v2.} \Cref{tab:factorial} crosses the decode cache (full per-loop KV or $R=4096$) with the prompt prefill (exact four-loop or one-loop body with a 512-token deep tail) on all 286 items, with four-loop parallel decoding. Neither shortcut changes accuracy significantly; the observed one-loop-prefill differences are $-1.4$ and $-2.8$ points, and its answers are longer.

\begin{table}[!ht]
\centering
\small
\begin{tabular}{l cc}
\toprule
Decode KV & 4-loop prefill & \makecell{1-loop body,\\4-loop tail}\\
\midrule
Full per-loop & 50.7 & 49.3\\
Window $R{=}4096$ & \textbf{52.4} & \ours49.7\\
\bottomrule
\end{tabular}
\caption{LongBench-v2 ($\le$122K tokens, 286 items): accuracy in \% for each combination (shaded: \FL{}; bold: best); paired differences in the text.}
\label{tab:factorial}
\end{table}

Window minus full KV: $+1.7$ $[-2.1, 5.9]$ points with four-loop prefill and $+0.3$ $[-3.1, 3.8]$ with one-loop prefill; one-loop minus four-loop prefill: $-1.4$ $[-5.9, 3.1]$ with full KV and $-2.8$ $[-6.6, 1.0]$ with the window.

\paragraph{Production precision.} On 100 GPQA-Diamond and 10 AIME 2025 problems, we ran four-loop decoding with full per-loop KV and four-loop prefill sequentially and in parallel in bf16 with the same Gumbel field. None of the 110 bf16 continuations was identical between the two, but accuracy did not differ significantly: $-3.0$ $[-9.0, 3.0]$ points on GPQA (71 vs.\ 74 correct) and $+10$ points on AIME (one discordant problem).

\paragraph{Loop count.} \Cref{tab:depthfull} gives the full loop-count comparison. In the \FL{} engine, \FL{} scores higher than one loop on GPQA ($+6.1$ $[0.5, 11.6]$ points) and AIME ($+13.3$ $[3.3, 26.7]$), and higher than two loops on GPQA ($+4.5$ $[0.0, 9.1]$); against three and four loops with full per-loop KV, all differences are within the intervals, which span about $\pm4$ points on GPQA, $\pm15$ on AIME and $\pm12$ on the 24 LongBench items. With a single sample of 30 AIME problems, three loops even score above four ($93.3$ vs.\ $80.0$), which illustrates this noise rather than a depth effect; the ten-seed estimate of four-loop decoding is 88.3 (\cref{tab:accuracy}). The native vLLM arms, run separately, show the same pattern.

\section{Experimental details}
\label{app:setup}

\paragraph{Decoding settings.} The default \FL{} configuration for Dory uses $W=K=4$, drafts after one loop and the coupled sampler. For Huginn, a sweep over $W\in\{8,16,32\}$ and draft depths 1 and 2 found $W=16$ with depth 1 fastest, and \cref{tab:cross} uses it. Prompts use each model's chat template with reasoning enabled, and answers are extracted after the end-of-reasoning marker. All models receive the same task questions; Qwen models use top-$k$ 20 and presence penalty 1.5 as recommended by their model cards, with an 81,920-token output budget on AIME and 32,768 tokens on all other tasks, Gemma~4 its generation config ($T=1$, top-$p$ 0.95, top-$k$ 64).

\paragraph{Four-loop reference prefill.} For GPQA, IFBench and AIME the $K{=}4$ reference of \cref{tab:accuracy} prefilled the last 512 prompt tokens with four loops and earlier ones with one; all IFBench prompts and all but five GPQA and two AIME prompts fit in 512 tokens, so these seven prompts were partially prefilled with one loop. For LongBench-v2 the whole prompt was prefilled with four loops.

\paragraph{Hardware and baselines.} Speed and memory are measured on one A100-80GB in bf16 at batch size one, generating 512 tokens at $T{=}1$ after a real-text prompt of the given length; memory is the peak allocated memory of the PyTorch allocator (decimal GB). One-loop and four-loop decoding are measured both in the \FL{} engine and in vLLM~0.33 with Dory's per-loop KV mode. The other models run in vLLM~0.33 with prefix caching off and one sequence at a time, with and without their own speculative decoders (multi-token-prediction heads for Qwen, the official drafter for Gemma~4), using each vendor's recommended thinking-mode sampling. Accuracy runs for GPQA, IFBench and AIME seeds 0--3 used V100 GPUs in fp16, LongBench-v2 and AIME seeds 4--9 A100 GPUs in bf16.

\paragraph{Statistics.} We report one sample per item and seed, paired bootstrap intervals that resample items (AIME: problems), and paired two-sided sign tests on the discordant items, those on which exactly one of two configurations succeeds. A non-significant test is not evidence of equivalence; with 198 GPQA questions, differences of two to three points cannot be resolved. For AIME, seeds repeat the same 30 problems, so we pool seeds only for common (problem, seed) pairs.

\section{Agentic evaluation protocols}
\label{app:agentic}

\begin{table*}[tp]
\centering
\small
\begin{tabular}{l r l rrr}
\toprule
 & Solved & \multicolumn{1}{c}{vs.\ $K{=}4$} & Time & Speed & Mem.\\
Variant & (\%) $\uparrow$ & \multicolumn{1}{c}{(points, 95\% CI)} & (s) $\downarrow$ & (tok/s) $\uparrow$ & (GB) $\downarrow$\\
\midrule
\grp{6}{$\tau^3$-bench banking}
$K{=}1$ & 6.7 & \z$-5.2$ \ci{-9.8, -0.5} & 711 & 54.2 & \textbf{13.6}\\
$K{=}4$ & \textbf{11.9} & \multicolumn{1}{c}{--} & 1536 & 18.8 & 24.8\\
\ourrow \FL{} & 10.8 & \z$-1.0$ \ci{-5.7, 3.6} & 877 & 41.0 & 14.2\\
Qwen3.5-4B$^\ast$ & 4.1 & \z$-7.7$ \ci{-12.4, -3.1} & \textbf{130} & \textbf{126.3} & 14.0\\
Qwen3.5-9B$^\ast$ & 4.6 & \z$-7.2$ \ci{-12.4, -2.6} & 187 & 82.3 & 23.4\\
\midrule
\grp{6}{SWE-bench Verified}
$K{=}1$ & 39.4 & $-14.4$ \ci{-18.4, -10.6} & 830 & 54.1 & 18.4\\
$K{=}4$ & \textbf{53.8} & \multicolumn{1}{c}{--} & 1418 & 19.0 & 41.3\\
\ourrow \FL{} & 52.4 & \z$-1.4$ \ci{-4.8, 2.0} & \textbf{748} & 43.6 & 19.0\\
Qwen3.5-4B$^\ast$ & 46.6 & \z$-7.2$ \ci{-11.4, -3.2} & 757 & \textbf{123.4} & \textbf{18.3}\\
Qwen3.5-9B$^\ast$ & 52.6 & \z$-1.2$ \ci{-5.6, 3.4} & 871 & 81.0 & 27.7\\
\bottomrule
\end{tabular}
\caption{Agentic benchmarks on one A100: Dory as the agent in the \FL{} engine and, for comparison, Qwen3.5 models in vLLM. $\tau^3$-bench banking: 97 tasks $\times$ 2 trials; solved is the percentage of the 194 task trials passed; memory is the median peak per request, engine sized for a 131K-token context. SWE-bench Verified: 500 issues, one attempt each, mini-SWE-agent; memory is the peak over all requests, engine sized for a 262K-token context. Time: mean wall-clock time per task or issue, including the simulated user, tool calls and tests. Speed: generated tokens divided by decode time over all replies, measured in the server, so it is lower than in \cref{tab:speed}, which measures the engine alone. The interval is a 95\% task (issue) bootstrap of the difference to four-loop Dory. $^\ast$Served by vLLM~0.33 in the same harness with the vendor's thinking-mode sampling, KV pool sized to one sequence of the same context; their short task times reflect early failures, mostly empty replies after reasoning. Bold: best per benchmark and column.}
\label{tab:tau3}
\end{table*}

\paragraph{$\tau^3$-bench banking.} We compared Dory's decoding modes in our own agent setups, starting with the banking domain of $\tau^3$-bench (tau2-bench v1.0.1, 97 tasks, two trials each) with Dory as the agent, served by the \FL{} engine through an OpenAI-compatible server, with one-loop decoding, four-loop decoding and \FL{}. The agent samples at $T{=}1$ and top-$p$ 0.95 with a 32K-token budget per reply; the conversations reach a median of 30K and a maximum of 152K tokens of context. The simulated user and the judge of the natural-language assertions are Qwen3.6-35B-A3B, run locally, and retrieval uses BM25, so the absolute scores are not comparable with NVIDIA's (14.7\% with four loops). \Cref{tab:tau3} shows the result. Four loops solve 5.2 points more task trials than one loop (95\% task-bootstrap interval $[0.5, 9.8]$); \FL{} keeps 4.1 of these points and is 1.0 point below four-loop decoding ($[-5.7, 3.6]$; 13 against 15 discordant trials). It takes 877\,s per task, 1.23$\times$ the time of one-loop decoding and 0.57$\times$ that of four-loop decoding, and its median request peak is 0.6\,GB above one-loop decoding. \FL{} generates 31\% more tokens than four-loop decoding: its replies are longer (980 against 831 tokens on average, close to one-loop decoding's 1027), and it takes slightly more turns (30.8 against 27.7 agent replies per task trial). Prefill of the growing conversations explains much of the time difference: four-loop decoding spent 16.6 GPU-hours on it, \FL{} 7.6. Qwen3.5-4B and Qwen3.5-9B, served by vLLM in the same harness, solve 4.1\% and 4.6\% of the task trials, significantly fewer than both four-loop Dory modes; 98 and 62 of their trials end on an empty reply after reasoning. Of the 17{,}131 Dory agent replies, one did not parse; 7 one-loop and 2 \FL{} replies ended inside the reasoning block and count as failures. Task trials that failed for infrastructure reasons were rerun once at Dory's native 262K context and counted with their result: trials that exceeded the 131K capacity (\FL{} 7, four loops 3, one loop 5) and 8 \FL{} trials whose simulator crashed.

\paragraph{SWE-bench Verified.} We also ran all 500 issues of SWE-bench Verified with one-loop decoding, four-loop decoding and \FL{}, one attempt each, with the same sampling, a 32K-token budget per reply and a 262K-token context. The agent is mini-SWE-agent~2.4.6~\citep{sweagent} with its SWE-bench prompts and a limit of 200 steps; every shell command runs in the issue's official container image, and the patches are graded with the official SWE-bench evaluator in a fresh container. On a validation sample of two issues per repository, every reference patch passes and every empty patch fails. Four-loop decoding resolves 53.8\% of the issues, below NVIDIA's 61.8\% with its own scaffold, and \FL{} 52.4\% (\cref{tab:tau3}; 41 issues solved only with four loops, 34 only with \FL{}, $p=0.49$). \FL{} takes 748\,s per issue against 1418\,s, a 1.9$\times$ speedup, and needs 19.0 instead of 41.3\,GB, although it generates 17\% more tokens per issue. Qwen3.5-4B and Qwen3.5-9B, served by vLLM in the same harness, resolve 46.6\% and 52.6\%; Qwen3.5-9B is level with \FL{} ($+0.2$ $[-4.4, 4.8]$ points) but takes 123\,s longer per issue ($[57, 183]$). One loop resolves 39.4\%, 13 points below \FL{} ($[-17.0, -9.0]$), and is not faster per issue (830\,s), because it needs more steps and replies. The audit found 21 of the 59{,}383 four-loop and \FL{} replies at the 32K budget, one issue that exceeded the context (\FL{}) and three that hit the step limit; they count as failures. In 14 shell commands the container did not start within the command's timeout under heavy node load; these were restarted, since the command had not run, and issues whose run was interrupted by such failures before this fix were restarted from scratch.

\section{Implementation}
\label{app:impl}

\paragraph{Ring buffers.} The implementation keeps one final cache per attention layer, exactly as one-loop decoding does, plus, for each loop of each recurrent attention layer, a \emph{ring buffer}: a fixed array of $R+W$ slots reused cyclically, in which position $u$ occupies slot $u \bmod (R+W)$, so that a new entry overwrites the one $R+W$ positions older. Here $W$ is the maximum number of tokens decoded simultaneously (\cref{sec:parallel}; $W=K=4$ for Dory); the extra $W$ slots keep entries that are still readable from being overwritten by tokens that are being decoded ahead. This extra storage does not depend on the context length: on Dory, $R=4096$ adds 0.6\,GB and $R=64$ about 0.1\,GB. The default configuration uses $R=4096$; \cref{app:tables} varies $R$.

\paragraph{Cache size and prefill.} Of Dory's 36 attention sublayers, 9 use global attention and 27 a 1024-token sliding window (the model's own attention span, unrelated to $R$); five of the global layers are in the recurrent block. At 4\,KiB per token and global layer, a one-loop or last-loop cache grows by $9\cdot4=36$\,KiB per token and a four-loop per-loop cache by $(4+4\cdot5)\cdot4=96$\,KiB; the sliding-window layers add a constant, and for them any $R\ge1024$ gives every deep token in their span its matching loop. The prompt body is prefilled in 2048-token chunks attending to the final cache of earlier chunks; then the deep tail is run with all $K$ loops, and its per-loop entries stay in the ring buffers for decoding. \Cref{eq:cache} governs decoding, not prefill. The implementation emits the first token from the prompt logits and then the final sample of each completed position, so its output runs one token ahead of the positions whose keys and values are complete; stopping rules act on emitted tokens.

\paragraph{CUDA engine.} The reference implementation is a PyTorch engine with a model-agnostic core and small adapters for Dory, Ouro and Huginn. Each decoding pass is captured as a CUDA graph, and the elementwise chains of the models (normalizations, rotary embeddings, gates, residual interpolation) are fused with \texttt{torch.compile}; without fusion the same algorithm is 2.0--2.5$\times$ slower (\cref{tab:ablation}). Attention during decoding uses a Triton kernel that splits the keys across thread blocks and receives a key range $[\text{lo}_i,\text{hi}_i)$ per query. It processes all in-flight queries of a key/value head in one program, so a long shared prefix is read once per pass, and it reads the per-loop ring buffers through per-query slot offsets; the final-cache and ring-buffer parts of a recurrent attention layer are computed in one launch and merged by log-sum-exp. Prefill uses PyTorch's fused attention kernels and avoids copying long prefixes for grouped-query attention by folding the query heads that share a KV head into the query dimension.

\paragraph{llama.cpp.} Our llama.cpp fork extends NVIDIA's Dory support with mixed-loop batches, the per-loop ring buffers, the shallow prefill and a \texttt{llama-dory-fast} tool that runs parallel loop decoding with coupled sampling. It runs on CUDA and CPU and works with quantized GGUF weights, including 4-bit Q4\_K\_M.

\paragraph{MLX.} An MLX port targets Apple Silicon. It implements the same cache semantics, scheduler and sampler. It keeps a separate preallocated ring buffer per loop and writes new entries in place, compiles the fixed-width projections and MLPs with \texttt{mx.compile}, and uses MLX's fused attention for long key ranges. For short wave passes, a small Metal kernel reads the final cache and the per-loop rings directly instead of gathering them into one tensor. Key ranges below 512 keys, CPU runs and fp32 runs keep the unfused attention arithmetic.

\paragraph{Validation.} We checked equivalence at the token level (\cref{sec:exact}). Each implementation reproduces sequential decoding, and the engines reproduce each other and an independent reference implementation of the models.

\section{Decode speed and context length}
\label{app:context}
\begin{figure*}[t]
\centering
\includegraphics[width=0.82\linewidth]{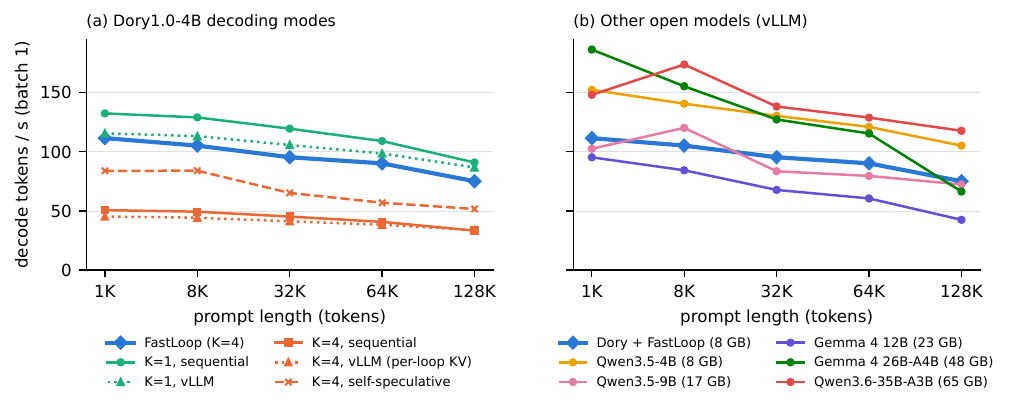}
\caption{Batch-1 decode speed against prompt length (tested lengths) on one A100-80GB. (a) Decoding modes of Dory1.0-4B; solid and dashed lines run in the \FL{} engine, dotted lines in vLLM. (b) \FL{} against other open models in vLLM~0.33, each at the faster of plain and speculative decoding at each length; bf16 weight memory in parentheses.}
\label{fig:speed}
\end{figure*}

\Cref{fig:speed}(a) shows that the speedup holds from 1K to 128K tokens of context: \FL{} stays within 16--20\% of one-loop speed in the same engine while four-loop decoding stays at 36--39\% of it. Decode rates of all schemes decline as prompts lengthen.

\section{Comparison with other open models}
\label{app:local}
\begin{table*}[tp]
\centering
\small
\setlength{\tabcolsep}{4.5pt}
\begin{tabular}{lll rrrr ccc}
\toprule
 & & & \multicolumn{2}{c}{Memory (GB) $\downarrow$} & Tok/s $\uparrow$ & KV growth $\downarrow$ & \multicolumn{3}{c}{Accuracy (\%) $\uparrow$}\\
\cmidrule(lr){4-5}\cmidrule(lr){6-6}\cmidrule(lr){7-7}\cmidrule(lr){8-10}
Model & Variant & Runtime & Weights & At 64K & At 8K & KiB/token & AIME & IFBench & LongBench\\
\midrule
\multirow{5}{*}{Dory1.0-4B} & $K{=}1$ & \FL{} engine & 8.0 & \textbf{11.1} & 129 & 36 & 71.7 & 73.0 & 45.1\\
 & $K{=}4$ & \FL{} engine & 8.0 & 16.8 & 49 & 96 & 88.3 & 77.7 & 50.7\\
 & \ours\FL{} & \ours\FL{} engine & \ours8.0 & \ours11.7 & \ours105 & \ours36 & \ours87.8 & \ours78.0 & \ours49.7\\
 & $K{=}1$ & vLLM & 8.0 & 13.3 & 113 & 36 & -- & -- & --\\
 & $K{=}4$ & vLLM & 8.0 & 20.8 & 44 & 96 & -- & -- & --\\
\midrule
\multicolumn{2}{l}{Qwen3.5-4B} & vLLM & \textbf{7.9} & 11.9 & 141 & 32 & 84.2 & 59.3 & 55.6\\
\multicolumn{2}{l}{Qwen3.5-9B} & vLLM & 16.7 & 21.3 & 120 & 32 & 88.3 & 68.7 & 55.9\\
\multicolumn{2}{l}{Gemma 4 12B} & vLLM & 22.8 & 32.5 & 84 & \textbf{16} & 79.2 & -- & 57.3\\
\multicolumn{2}{l}{Gemma 4 26B-A4B} & vLLM & 47.5 & 57.2 & 155 & 20 & 89.2 & \textbf{80.3} & \textbf{62.6}\\
\multicolumn{2}{l}{Qwen3.6-35B-A3B} & vLLM & 64.6 & 72.4 & \textbf{174} & 20 & \textbf{92.5} & 70.0 & 58.0\\
\bottomrule
\end{tabular}
\caption{Measured by us: Dory1.0-4B and open models a single user might run locally, one A100-80GB, bf16. Memory: peak while decoding 512 tokens after a 64K-token prompt; the other models and the Dory vLLM rows run in vLLM with the KV pool sized to one such sequence (vLLM $K{=}4$ uses per-loop KV). Decode speed at an 8K context, for the other models the better of plain and speculative decoding; Dory $K{=}1$ and $K{=}4$ decode sequentially. KV growth: cache growth per context token; \FL{} adds a fixed 0.6\,GB of ring buffers. AIME 2025: mean over 4--10 seeds; IFBench: prompt-level loose accuracy, 300 prompts, 32K-token budget, one seed; LongBench-v2: 286-item subset ($\le$122K tokens). Dory accuracy is from \cref{tab:accuracy} ($K{=}4$: the four-loop reference); --: not run in vLLM. Gemma~4 26B-A4B and Qwen3.6-35B-A3B are mixture-of-experts models~\citep{qwen35,qwen36,gemma4}. Bold: best per column.}
\label{tab:competitors}
\end{table*}
\begin{table*}[tp]
\centering
\small
\setlength{\tabcolsep}{6pt}
\begin{tabular}{l ccccc}
\toprule
Model & IFBench & SWE-V & TB 2.1 & $\tau^3$ & GDPval\\
\midrule
Dory1.0-4B, $K{=}1$ & 74.3 & 50.3 & 12.5 & 11.6 & 815\\
Dory1.0-4B, $K{=}4$ & \textbf{79.0} & 61.8 & 22.2 & \textbf{14.7} & 967\\
\midrule
Qwen3.5-4B & 53.8 & 54.7 & 15.0 & \z5.0 & 424\\
Qwen3.5-9B & 59.0 & 61.0 & 24.0 & \z7.2 & 546\\
Gemma 4 26B-A4B & 77.9 & 57.4 & 35.0 & 13.7 & 752\\
Qwen3.6-35B-A3B & 57.4 & \textbf{73.4}\rlap{$^\ddagger$} & \textbf{43.0} & \z9.5 & \textbf{987}\\
\bottomrule
\end{tabular}\par\vspace{3pt}
{\raggedright\footnotesize IFBench (\%); SWE-V: SWE-bench Verified (\%); TB: Terminal-Bench 2.1 (\%); $\tau^3$: $\tau^3$-bench banking (\%); GDPval: GDPval-AA v2 Elo.\par}
\caption{Benchmark scores reported by NVIDIA~\citep{dory}, not measured by us and without \FL{}; the Qwen3.6-35B-A3B SWE-bench score$^\ddagger$ is reported by Qwen. Gemma~4 12B is not in the model card. Our own agentic runs are in \cref{tab:tau3}. Bold: best per column.}
\label{tab:card}
\end{table*}

\paragraph{Memory and accuracy against other open models.} The clearest difference is memory (\cref{tab:competitors}). With a 64K-token prompt and the KV pool sized to exactly one sequence, \FL{} needs 11.7\,GB, as much as Qwen3.5-4B and about half as much as Qwen3.5-9B; the two mixture-of-experts models need five to six times as much. Part of the gap is the runtime: in vLLM, Dory needs 2.2--4.0\,GB more than in the \FL{} engine. At this footprint, NVIDIA's four-loop scores (\cref{tab:card}) put Dory ahead of Qwen3.5-4B on SWE-bench Verified, Terminal-Bench, $\tau^3$-bench and GDPval-AA, on par with or ahead of Qwen3.5-9B and Gemma~4 26B-A4B except on Terminal-Bench, and behind Qwen3.6-35B-A3B except on $\tau^3$-bench. On LongBench-v2 Dory trails all competitors, with or without \FL{}.

\paragraph{Math reasoning.} We run AIME 2025 for all models ourselves, with the same 30 prompts and each vendor's recommended thinking-mode sampling (four seeds for each other model, six for \FL{} and ten for four-loop Dory); Gemma~4 has Dory's 32K-token output budget, and Qwen, whose answers are about twice as long, its recommended 81,920. We estimate the decoding time per answer as the mean answer length, reasoning included, divided by the decode speed measured at half that length. \FL{} solves 87.8\% at 11.7\,GB and about 2.5 minutes per answer. Qwen3.5-4B, with the same memory, solves 84.2\% in 4.6 minutes; Qwen3.5-9B matches four-loop Dory's accuracy (88.3\%) but needs 21.3\,GB and 5.5 minutes, as long as four-loop Dory. Only the two mixture-of-experts models are more accurate, Gemma~4 26B-A4B (89.2\%, 1.6 minutes) and Qwen3.6-35B-A3B (92.5\%, 3.5 minutes), at 5--6$\times$ the memory. Truncated answers count as wrong; 3--11\% of the other models' answers hit their budget, against 11\% for \FL{}.

\Cref{tab:competitors} lists accuracy, memory and speed of Dory with and without \FL{} next to the open models of \cref{fig:teaser}. Cross-model quality comparisons cover AIME 2025 and LongBench-v2; within Dory, GPQA serves to compare decoding modes (\cref{tab:accuracy}).

\section{Exactness of the implementations}
\label{app:exact}
\label{sec:exact}

We first validated the scheduler and cache invariants of \cref{thm:exact} by randomized testing on an abstract model without floating point, in which $E$, $F$, $D$, the keys and values and the noise field are integer hash functions. On 40{,}000 random configurations, 20{,}000 general and 20{,}000 focused on boundary cases ($K\le6$, $W\le R$, ring buffers of $R+W$ slots, deep and shallow prompt entries, sliding-window layers, nucleus thresholds, and models whose predictions change in 0--100\% of loops), Algorithm~\ref{alg:wave} emitted exactly the tokens of the sequential reference. Deliberately broken variants (reading one position past the window, stale in-flight entries, keeping the state of a replaced draft, not discarding later drafts, or ring buffers of $R+W-3$ slots) each failed on 20--100\% of the configurations. Ring buffers of $R+W-2$ slots still gave exact outputs; the Lean formalization (\cref{app:proof}) proves that $R+W-2$ slots suffice for $W\ge2$ and $R$ for $W=1$. The implementation uses $R+W$.

In fp32, the CUDA engine reproduces an independent reference implementation of Dory token-for-token with one and four loops, and parallel loop decoding reproduces sequential decoding for greedy decoding and sampling on Dory, Ouro and Huginn (18 checks: six against the independent reference, twelve parallel against sequential). On Dory with two prompts and 3000 sampled tokens each, $R=4096$ and $R=40000$ produce identical outputs, both sequentially and with parallel decoding; at this length no generated token leaves the 4096-token window. To test eviction, we generate 10,240 sampled tokens ($T=1$, top-$p$ 0.95, end-of-sequence disabled) for two AIME prompts with $R=4096$ in fp32: parallel and sequential decoding emit identical sequences, 10,240 of 10,240 tokens each, although for the last 6,000 tokens the per-loop entries of the oldest generated tokens have been evicted and their ring slots reused. The MLX port, run on CPU, matches the CUDA engine on all 64 greedy tokens for one and four loops, with prefill logits within $9\times10^{-5}$. In the llama.cpp port, parallel and sequential decoding agree on 256 of 256 tokens, and the port matches the Python engine on 128 of 128 greedy tokens for short and for long contexts on GPU, and at 1K-token contexts on CPU. On CPU with 4-bit weights and an 8K context, parallel and sequential decoding diverge after 43 tokens: llama.cpp quantizes activations to 8 bits, and batched and single-row matrix products round differently before that step. With single-row products in the same graph, all 8,256 intermediate vectors are bit-identical.

\section{Consumer hardware}
\label{app:consumer}

\begin{table*}[t]
\centering
\small
\begin{tabular}{ll cccc c}
\toprule
 & & \multicolumn{4}{c}{Decode tok/s $\uparrow$} & Peak GB $\downarrow$\\
\cmidrule(lr){3-6}\cmidrule(lr){7-7}
Model & Variant & 1K & 8K & 32K & 64K & 64K\\
\midrule
\multirow{3}{*}{Dory1.0-4B} & $K{=}1$, sequential (reference) & 77.0 & 73.2 & 66.5 & 59.1 & 12.9\\
 & $K{=}4$, sequential & 28.3 & 27.0 & 24.8 & 21.8 & 25.2\\
 & \ours\FL{} & \ours64.0 & \ours56.0 & \ours52.8 & \ours48.0 & \ours\textbf{12.9}\\
\midrule
Qwen3.5-4B & vLLM & \textbf{78.6} & \textbf{67.1} & \textbf{60.5} & \textbf{50.5} & 13.0\\
Qwen3.5-9B & vLLM & 49.1 & 53.6 & 33.6 & 30.0 & 22.3\\
\bottomrule
\end{tabular}
\\[6pt]
\begin{tabular}{ll cc cc}
\toprule
 & & \multicolumn{2}{c}{Greedy, tok/s $\uparrow$} & \multicolumn{2}{c}{Sampling, tok/s $\uparrow$}\\
\cmidrule(lr){3-4}\cmidrule(lr){5-6}
Weights & Variant & 8K & 32K & 8K & 32K\\
\midrule
\multirow{3}{*}{f16} & Stock, $K{=}1$ (reference) & 54.5 & 20.8 & 53.6 & 20.3\\
 & Stock, $K{=}4$ & 21.3 & \z8.0 & 21.2 & \z7.9\\
 & \ours\FL{} & \ours\textbf{48.3} & \ours\textbf{20.6} & \ours\textbf{49.1} & \ours\textbf{20.5}\\
\midrule
\multirow{3}{*}{Q4\_K\_M} & Stock, $K{=}1$ (reference) & 83.0 & 24.4 & 75.1 & 24.2\\
 & Stock, $K{=}4$ & 32.7 & \z9.2 & 29.1 & \z9.2\\
 & \ours\FL{} & \ours\textbf{44.6} & \ours\textbf{19.0} & \ours\textbf{43.3} & \ours\textbf{18.6}\\
\bottomrule
\end{tabular}
\caption{Dory1.0-4B on one RTX 3090 (24\,GB), batch one, 512 generated tokens, three repetitions; same protocols, prompts and code as on the A100. Upper block: CUDA engine, bf16, $T{=}1$, top-$p$ 0.95, and Qwen3.5 in vLLM~0.32 (faster of plain and multi-token-prediction decoding); decode tokens/s and peak GPU memory (NVML, GB) per prompt length. Lower block: llama.cpp, unmodified (stock) against our fork, decode tokens/s at 8K / 32K prompts; sampling: $T{=}1$, top-$p$ 0.95 with stock's native sampler. Bold: best per column (and weight format), not counting the one-loop reference.}
\label{tab:rtx3090}
\end{table*}

\paragraph{RTX 3090.} To check that the A100 results carry over to the hardware of a local user, we ran the same benchmarks on one RTX 3090 (\cref{tab:rtx3090}). In the CUDA engine, \FL{} decodes 2.1--2.3$\times$ faster than sequential four-loop decoding and at about 80\% of one-loop speed, as on the A100; at a 64K-token prompt it needs 12.9\,GB against 25.2\,GB (NVML, including loading) for four loops, close to the card's 24\,GiB, and its first token arrives after 19\,s instead of 52\,s. Against Qwen3.5-9B in vLLM, \FL{} decodes faster at every prompt length with about half the memory; Qwen3.5-4B remains somewhat faster per token. In llama.cpp, the fork decodes 2.3--2.6$\times$ faster than unmodified four-loop decoding with f16 weights and 1.4--2.1$\times$ with 4-bit weights, prefills a 32K-token prompt 2.4$\times$ faster and needs 7.3\,GiB less memory with f16 weights. Parallel and sequential decoding emit identical tokens on the 3090 in the fp32 CUDA engine and in greedy f16 llama.cpp.

\begin{table}[t]
\centering
\small
\setlength{\tabcolsep}{2.2pt}
\begin{tabular}{ll rr rr}
\toprule
 & & \multicolumn{2}{c}{Decode tok/s $\uparrow$} & TTFT & Peak\\
\cmidrule(lr){3-4}
Model & Variant & Greedy & Sampling & s\,$\downarrow$ & GiB\,$\downarrow$\\
\midrule
\multirow{3}{*}{Dory} & $K{=}1$ (ref.) & 10.7 & 10.8 & 4.2 & 8.0\\
 & $K{=}4$ & 4.3 & 4.4 & 10.7 & \textbf{8.4}\\
 & \ours\FL{} & \ours9.5 & \ours8.8 & \ours7.4 & \ours\textbf{8.4}\\
\midrule
Qwen3.5-4B & mlx-lm & \textbf{9.7} & \textbf{9.6} & \textbf{3.1} & \textbf{8.4}\\
\bottomrule
\end{tabular}
\caption{MLX on a MacBook Air (Apple M3, 16\,GB unified memory), Dory1.0-4B and Qwen3.5-4B in bf16, batch one, 1K-token prompt, 256 generated tokens. Decode tokens/s (median of two repetitions; Qwen3.5-4B in mlx-lm: one repetition), time to first token (greedy) and peak MLX memory including weights. Sampling: $T{=}1$, top-$p$ 0.95. $K{=}1$ and $K{=}4$ decode sequentially. Bold: best per column, not counting the one-loop reference.}
\label{tab:mac}
\end{table}

\paragraph{MacBook Air M3.} We also ran the MLX port on a MacBook Air with an M3 chip and 16\,GB of unified memory (\cref{tab:mac}). With 1K-token prompts, \FL{} decodes 2.2$\times$ (greedy) and 2.0$\times$ (sampling) faster than sequential four-loop decoding, at 89\% and 81\% of one-loop speed, and about as fast as Qwen3.5-4B in mlx-lm. At 1K tokens the caches are small, so the memory of all variants is dominated by the bf16 weights. With longer prompts, the four-loop and \FL{} runs hit our memory guard or started to swap, so 1K tokens is the longest prompt with a complete matched comparison on this machine. In bf16 on the Apple GPU, parallel and sequential decoding agree on all 128 greedy tokens with one loop; with four loops they first differ after 29 and 39 tokens, as in bf16 on CUDA, where different matrix shapes round differently (\cref{app:controls}); the fp32 check does not fit into 16\,GB.

\section{Local runtimes}
\label{app:runtimes}
\begin{table*}[t]
\centering
\small
\begin{tabular}{ll cc cc cc}
\toprule
 & & \multicolumn{2}{c}{Greedy, tok/s $\uparrow$} & \multicolumn{2}{c}{Sampling, tok/s $\uparrow$} & \multicolumn{2}{c}{32K prompt $\downarrow$}\\
\cmidrule(lr){3-4}\cmidrule(lr){5-6}\cmidrule(lr){7-8}
Weights & Variant & 8K & 32K & 8K & 32K & TTFT (s) & Peak (GiB)\\
\midrule
\multirow{3}{*}{f16} & Stock, $K{=}1$ (reference) & \z87 & 54 & -- & -- & 10.0 & 13.7\\
 & Stock, $K{=}4$ & \z34 & 21 & 32 & 20 & 25.8 & 21.6\\
 & \ours\FL{} & \ours\textbf{\z66} & \ours\textbf{44} & \ours\textbf{67} & \ours\textbf{44} & \ours\textbf{11.1} & \ours\textbf{14.1}\\
\midrule
\multirow{3}{*}{Q4\_K\_M} & Stock, $K{=}1$ (reference) & 102 & 60 & -- & -- & 12.0 & \z9.0\\
 & Stock, $K{=}4$ & \z40 & 23 & 38 & 22 & 31.0 & 16.9\\
 & \ours\FL{} & \ours\textbf{\z61} & \ours\textbf{38} & \ours\textbf{44} & \ours\textbf{34} & \ours\textbf{13.1} & \ours\textbf{10.3}\\
\bottomrule
\end{tabular}
\caption{llama.cpp on one A100-80GB, Dory1.0-4B, batch one, 512 generated tokens, median of three runs. Stock: unmodified llama.cpp with NVIDIA's Dory support and per-loop KV, four-loop prefill for $K{=}4$, and its native sampler chain. \FL{}: our fork (window $R=4096$, one-loop prompt body, 512-token deep tail) with its coupled sampler. Same GGUF weights, KV precision, batch sizes and prompts throughout. Sampling: $T{=}1$, top-$p$ 0.95 (stock $K{=}1$ not run in this setting). TTFT and peak memory (GiB, NVML) at a 32K-token prompt, greedy. Bold: better of stock $K{=}4$ and \FL{}.}
\label{tab:llamacpp}
\end{table*}
\begin{table*}[t]
\centering
\small
\begin{tabular}{l ccc ccc}
\toprule
 & \multicolumn{3}{c}{GPQA} & \multicolumn{3}{c}{AIME 2025}\\
\cmidrule(lr){2-4}\cmidrule(lr){5-7}
Variant & Unquantized & int8 & Q4\_K\_M & Unquantized & int8 & Q4\_K\_M\\
\midrule
$K{=}1$ & 66.2 & -- & 60.1 & 75.0 & -- & 58.3\\
$K{=}4$ & \textbf{74.7} & -- & 67.2 & \textbf{90.0} & -- & 68.3\\
\ourrow \FL{} & 72.2 & 73.2 & \textbf{68.2} & 86.7 & 86.7 & \textbf{76.7}\\
\bottomrule
\end{tabular}
\caption{Accuracy under weight quantization (emulated, fp16 compute on V100). GPQA: 198 questions, seed 0. AIME 2025: mean over seeds 0 and 1 (Q4\_K\_M \FL: 83.3 and 70.0). The unquantized runs use the same hardware, precision and seeds. --: int8 evaluated for \FL{} only. Bold: best per column where variants are compared.}
\label{tab:quant}
\end{table*}

\paragraph{Summary.} In fp32, parallel loop decoding reproduces sequential decoding token for token on Dory, Ouro and Huginn, and on Dory the CUDA, llama.cpp and MLX implementations agree with each other in the tested cases (\cref{app:exact}). In llama.cpp, \FL{} prefills a 32K-token prompt 2.3--2.4$\times$ faster than unmodified four-loop llama.cpp with 6.6--7.5\,GiB less memory, and decodes 1.4--2.2$\times$ faster with f16 weights and 1.1--1.7$\times$ with 4-bit weights (\cref{tab:llamacpp}). With emulated 8-bit weights we measure no accuracy loss for \FL{}; emulated 4-bit Q4\_K\_M weights cost \FL{} 4.0 GPQA and 10.0 AIME points, and one- and four-loop decoding 6--22 points (\cref{tab:quant}).

\Cref{tab:llamacpp} compares the fork with unmodified llama.cpp under matched settings. In every configuration, \FL{} prefills a 32K-token prompt 2.3$\times$ faster than stock four-loop decoding and needs 6.6--7.5\,GiB less memory, close to stock one-loop decoding. With f16 weights, \FL{} decodes 1.9--2.1$\times$ as fast as stock four-loop decoding from 1K to 32K tokens with greedy decoding and 1.4--2.2$\times$ with top-$p$ sampling against stock's native sampler. With 4-bit weights it is 1.5--1.7$\times$ as fast with greedy decoding and 1.1--1.5$\times$ with sampling. These numbers use a batched GPU sampler for all in-flight tokens, value-cache reads without copies and CUDA graphs in the fork. On an AVX2 CPU (EPYC 7713) at an 8K prompt with sampling, \FL{} decodes 1.33$\times$ as fast as stock four-loop decoding with 8 threads but 0.70$\times$ with 32 threads; including its 2.3$\times$ faster prefill, it produces 512 tokens 1.80$\times$ and 1.28$\times$ sooner and needs 1.6\,GiB less memory. The optimized builds reproduce the tokens of the original fork in all 46{,}080 GPU comparisons of the same mode, greedy and sampled, and its sequential and parallel CPU paths agree on all 9{,}216 tested greedy positions.

\paragraph{Weight quantization.} Local runtimes usually store weights in 8 or 4 bits. \Cref{tab:quant} measures what this does to accuracy. We round the weights to each format and run the dequantized model in the \FL{} engine in fp16 on V100 GPUs, so the table isolates the accuracy effect; memory and speed of real low-bit kernels are those of \cref{tab:llamacpp}. Int8 is symmetric per-channel rounding of all linear layers and the output layer, with the embeddings left unchanged; Q4\_K\_M uses the exact weights of the 4-bit GGUF file of \cref{tab:llamacpp}, 2.4\,GB instead of 8.0\,GB. With int8 we measure no loss for \FL{}. The emulation rounds weights only; llama.cpp also quantizes activations to 8 bits, which we do not model. Q4\_K\_M lowers every score substantially: by 6 and 7.5 GPQA points with one and four loops, and by 17 and 22 AIME points on matched seeds. Four loops still beat one loop by 7 GPQA points (8.5 unquantized) and 10 AIME points (15 unquantized). Under Q4\_K\_M, \FL{} and four-loop decoding do not differ significantly (GPQA 68.2 against 67.2; AIME 76.7 against 68.3, 5 against 1 problems, sign test $p=0.22$). These results concern one 4-bit export of one model; on Dory, emulated 8-bit weights did not lower \FL{}'s scores, while the 4-bit export did.

\section{Cache sensitivity and other looped models}
\label{app:tables}
\begin{table*}[tp]
\centering
\small
\begin{tabular}{l cccc rrr c}
\toprule
 & \multicolumn{4}{c}{Accuracy (\%) $\uparrow$} & \multicolumn{3}{c}{Decode tok/s $\uparrow$} & Peak GB $\downarrow$\\
\cmidrule(lr){2-5}\cmidrule(lr){6-8}\cmidrule(lr){9-9}
Window & GPQA-Diamond & IFBench & AIME 2025 & LongBench-v2 & 1K & 32K & 128K & 128K\\
\midrule
$R{=}\infty$ & \textbf{74.7}\rlap{$^\dagger$} & 77.7\rlap{$^\dagger$} & \textbf{88.3}\rlap{$^\dagger$} & 49.3 & 108 & 95 & 74 & 13.9\\
\ourrow $R{=}4096$ & 72.2 & \textbf{78.0} & 87.8 & 49.7 & 112 & 95 & 75 & 14.1\\
$R{=}1024$ & \textbf{74.7} & 77.7 & 85.8 & \textbf{51.7} & 114 & 97 & 75 & 13.9\\
$R{=}64$ & 73.2 & \textbf{78.0} & 85.0 & 51.0 & \textbf{117} & \textbf{98} & \textbf{77} & \textbf{13.6}\\
\bottomrule
\end{tabular}\par\vspace{3pt}
{\raggedright\footnotesize $^\dagger$ Repeats the four-loop score: with $R$ larger than the output and prompts shorter than the 512-token deep tail, the reference equals four-loop decoding. All IFBench prompts, 193 of 198 GPQA prompts and 28 of 30 AIME prompts fit in the 512-token tail; the scores are those of \cref{tab:accuracy}, not separate runs.\par}
\caption{\FL{} with different per-loop windows $R$, all with one-loop prefill of the prompt body (accuracy as in \cref{tab:accuracy}; speed and memory on one A100, bf16, generating 512 tokens, so $R=\infty$ allocates per-loop entries for only 512 generated tokens and needs less memory than the preallocated $R=4096$ ring). LongBench-v2 at $R=\infty$ is measured and differs from the 50.7 of \cref{tab:accuracy}, which uses four-loop prefill. Shaded: default window; bold: best per column.}
\label{tab:window}
\end{table*}
\begin{table*}[tp]
\centering
\small
\begin{tabular}{l c cc cc}
\toprule
 & & \multicolumn{2}{c}{Previous-loop entries} & \multicolumn{2}{c}{First-loop entries}\\
\cmidrule(lr){3-4}\cmidrule(lr){5-6}
Model & Median $\rho$ & KL & Argmax agreement & KL & $\Delta$NLL\\
\midrule
Dory1.0-4B & 0.25 & 0.02--0.05 & 0.949--0.960 & 0.05--0.10 & +0.02 to +0.05\\
Ouro-2.6B & 1.03 & 0.20--0.27 & 0.81--0.87 & 0.94--1.29 & +0.9 to +1.3\\
\bottomrule
\end{tabular}
\caption{Teacher-forced sensitivity of the next-token distribution to stale keys and values of other tokens at the operating depth $K{=}4$ (4 domains $\times$ 8 sequences $\times$ 512 tokens). ``Previous loop'': loop $j$ sees loop $j{-}1$ entries; ``first loop'': all loops see loop-1 entries. KL is $\mathrm{KL}(p_{\text{exact}}\,\|\,p_{\text{stale}})$ of the next-token distribution; $\Delta$NLL is the change of the next-token loss; in the previous-loop variant, loop 1 attends exactly. $\rho$ is the median over tokens of the largest eigenvalue magnitude of one loop's Jacobian with respect to the token's own state, with the keys and values of earlier tokens frozen, at the state reached after many loops, estimated by Arnoldi iteration.}
\label{tab:fidelity}
\end{table*}
\begin{table*}[tp]
\centering
\small
\begin{tabular}{l c c c cc cc}
\toprule
 & & & & \multicolumn{2}{c}{Passes per token $\downarrow$} & \multicolumn{2}{c}{Decode speedup $\uparrow$}\\
\cmidrule(lr){5-6}\cmidrule(lr){7-8}
Model & $K$ & $a_1$ & $W$ & Shortcuts & Exact only & Shortcuts & Exact only\\
\midrule
Dory1.0-4B & \z4 & 0.89--0.94 & \z4 & \ours1.17--1.31 & 1.23--1.45 & \ours1.8--2.0$\times$ & 1.6--1.9$\times$\\
Ouro-1.4B & \z4 & 0.57--0.82 & \z4 & 2.1--2.7 & \ours2.1--2.5 & 1.3--1.6$\times$ & \ours1.2--1.5$\times$\\
Huginn-0125 & 32 & 0.28--0.50 & 16 & 5.1--6.8 & \ours5.6--8.1 & 1.9--2.5$\times$ & \ours1.5--2.1$\times$\\
\bottomrule
\end{tabular}
\caption{Parallel loop decoding with and without the cache shortcuts (one A100, bf16, $T{=}1$, top-$p$ 0.95, 256 tokens; continuations of three novel excerpts at 1K and 3K tokens, ranges over the six runs). Shortcuts: window $R{=}64$ and one-loop prompt-body prefill. Exact only: full per-loop cache and full-depth prefill (token equality with sequential decoding holds in exact arithmetic, \cref{app:exact}). Speedup over sequential decoding in the same configuration. $a_1$ as in \cref{fig:criterion}; $W$: maximum in-flight tokens. Shaded: recommended configuration (\cref{tab:models}); Huginn's recommended window with full-depth prefill was not measured separately. Raw-text continuation causes more draft rejections than the prompts of \cref{tab:speed}.}
\label{tab:cross}
\end{table*}

\begin{table*}[tp]
\centering
\small
\begin{tabular}{l ll}
\toprule
 & \makecell[l]{Variable-loop research\\checkpoint, 3 passes} & \makecell[l]{Inkling 2 Mini,\\3 passes}\\
\midrule
\grp{3}{Task score, difference to exact (points) $\uparrow$}
Window $R{=}4096$ (primary) & \z$+0.6$ \ci{-0.7, +1.8} \,{\scriptsize$n{=}840$} & \z$+3.3$ \ci{+1.0, +5.6} \,{\scriptsize$n{=}560$}\\
Window $R{=}1024$ (diagnostic) & \z$+0.3$ \ci{-1.1, +1.7} & \z$+3.7$ \ci{+1.3, +6.1}\\
One-pass document prefill (separate test) & \z$-3.9$ \ci{-5.6, -2.2} \,{\scriptsize$n{=}840$} & $-16.1$ \ci{-20.7, -11.8} \,{\scriptsize$n{=}206$}\\
\midrule
\grp{3}{NLL at 32K, difference to exact (nats/token) $\downarrow$}
Window $R{=}4096$ & \z$+0.001$ \ci{-0.001, +0.003} & \z$+0.008$ \ci{+0.003, +0.014}\\
\midrule
\grp{3}{Other measurements}
Retained cache at 32K, exact $\to$ $R{=}4096$ & \z1.25 $\to$ 0.78\,GB & \z1.25 $\to$ 0.78\,GB\\
One-pass agreement $a_1$ (teacher-forced) & \z0.88--0.94 & \z0.61--0.80\\
\bottomrule
\end{tabular}
\caption{Cache policies on Inkling (reference implementation, bf16, three-pass prefill unless stated). Task scores: pooled difference to exact per-pass attention in points, paired 95\% CI. NLL: change of next-token loss (nats/token) on the last 512 tokens of 30 PG19~\citep{pg19} windows of 32K tokens, teacher-forced. Retained cache: per-pass keys, values and convolution histories kept at 32K tokens (decimal GB); peak GPU memory of the reference implementation did not decrease. $a_1$: teacher-forced greedy agreement of the one-pass and final predictions on code, GSM8K and Wikipedia text; $n$: matched pairs.}
\label{tab:inkling}
\end{table*}
\begin{figure}[!ht]
\centering
\includegraphics[width=0.85\linewidth]{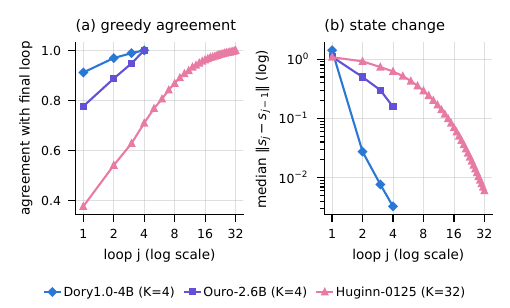}
\caption{(a) Teacher-forced greedy agreement between the prediction after $j$ loops and the final-loop prediction (not sampled draft acceptance); (b) norm of the change of the recurrent state per loop (mean of per-domain medians). Both axes of (b) and the loop axis of (a) are logarithmic. Averages over code, GSM8K and Wikipedia text (12 sequences of up to 384 tokens per domain); Ouro-2.6B shown; speed in \cref{tab:cross} is measured on Ouro-1.4B.}
\label{fig:criterion}
\end{figure}

\paragraph{Window size.} \Cref{tab:window} varies the per-loop window $R$ of \FL{}; all settings prefill the prompt body with one loop and the last 512 prompt tokens with four. $R=\infty$ keeps per-loop entries for every generated token. No accuracy difference on GPQA, IFBench and LongBench-v2 is significant. On AIME, whose answers average 16K tokens, $R=64$ is 3.3 points below four-loop decoding (problem level: 1 vs.\ 6 problems, sign test $p=0.13$, bootstrap interval $[-7.0, -0.3]$) and runs out of budget more often (14.0\% vs.\ 10.7\% truncated), while $R=4096$ is within 1.1 points. On GPQA the three finite windows order as 1024 above 64 above 4096 on the first seed (74.7, 73.2, 72.2); the differences are not significant and consistent with sampling variation, and on the second seed $R=64$ and $R=4096$ both score 73.2 against 73.7 for four-loop decoding. Prefilling the LongBench-v2 context with four loops instead of one, with $R=64$, gives 53.1, within noise of both one-loop prefill (17 vs.\ 23 discordant, $p=0.43$) and the four-loop reference (22 items solved only with four-loop prefill, 15 only by the reference, $p=0.32$). Smaller windows decode up to 5\% faster than $R=4096$ and save up to 0.5\,GB.

\paragraph{Huginn prefill.} On the first 600 GSM8K test problems (greedy, fp16, $K{=}32$, $R{=}64$, $W{=}16$, 1024-token cap, A100), prefilling the prompt body with one loop and only the last 32 prompt tokens with all 32 loops lowers Huginn's accuracy from 44.3\% with full-depth prefill to 1.8\% (paired difference $-42.5$ $[-46.7, -38.5]$ points; 2 vs.\ 257 discordant problems), and 24\% of its answers hit the cap, against 3\%. Plausibly, because Huginn starts each token from a random state and needs many loops to converge, its one-loop keys and values of the prompt are far from those its later loops expect.

\section{Cache shortcuts on Inkling 2 Mini}
\label{app:inkling}

\paragraph{Protocol.} \Cref{tab:inkling} evaluates the cache policies on Inkling 2 Mini~\citep{inkling} and the variable-loop research checkpoint TML-d24-varloop-research~\citep{inklingvarloop}, both looped mixture-of-experts models, in the reference Hugging Face implementation (bf16, three passes, prefill chunks of at most 1024 tokens, prompts that disable reasoning, short greedy answers or option log-probabilities). In the window arms, an earlier position at query distance strictly below $R$ is read with the keys and values of the same pass, and older positions with the third-pass entries of the same layer from the windowed run; the current position uses its own pass. Local layers see at most 1023 earlier positions, so both positive windows only change global attention. Short-convolution histories stay per pass, and an independent position-tagged cache-read checker verified 14{,}166 causal reads per configuration for correct cache, mask and position alignment. Task cells are LongBench HotpotQA, 2WikiMultihopQA and MuSiQue (F1), RULER-style~\citep{ruler} single needle, multiple keys, multiple values, variable tracking and HotpotQA in a haystack at nominal 8K and 32K tokens, and LongBench-v2 (60 items per cell for the research checkpoint, 40 for Inkling 2 Mini). Intervals are paired bootstrap intervals that resample items within cells.

\paragraph{Window.} The pre-specified decision required the lower bound for $R=4096$ to exceed $-2$ points on both checkpoints; $R=1024$ is a diagnostic. The pooled results meet the margin, but single cells move and their intervals are nominal: on the research checkpoint, 32K variable tracking drops by 8.0 points $[-15.0, -0.7]$ at $R=4096$, and Inkling 2 Mini's LongBench-v2 drops by 7.5 points $[-17.5, 0.0]$ at $R=1024$. Pooled non-inferiority therefore does not extend to every task, nor to longer contexts or long generations.

\paragraph{One-pass prefill (separate test).} The one-pass prefill row comes from a separate test that prefills the document with one pass and runs the question, the delimiter and the answer with three; later-pass document slots inherit the first-pass keys, values and convolution state. Its research-checkpoint estimate is the frozen analysis at a futility stop (840 pairs) whose rule was added after an interim look, so its interval is nominal; Inkling 2 Mini's estimate comes from 206 pairs of the stopped secondary run, on which its answers also hit the length cap far more often (47\% vs.\ 18\%). Retained storage counts the per-pass keys, values and convolution histories kept after prefill; the peak memory of the unoptimized reference implementation rose by about 1.6\,GiB.

\end{document}